\documentclass[twoside]{article}
\usepackage[preprint]{aistats2027}

\usepackage{latexsym}
\usepackage{amsmath,amssymb,amsthm}
\usepackage{mathtools}
\usepackage{bm}
\usepackage{bbm}
\usepackage{accents}

\usepackage{graphicx}
\usepackage{float}
\usepackage{booktabs}
\usepackage{caption}
\usepackage{subcaption}

\usepackage{enumitem}

\usepackage{xcolor}

\usepackage{tikz}
\usepackage{mathrsfs}
\usepackage[toc,page]{appendix}

\usepackage{algorithm}
\usepackage{algpseudocode}

\usepackage{multirow}
\usepackage{makecell}

\usepackage{natbib}

\usepackage{xspace}

\usepackage[
    colorlinks=true,
    linkcolor=blue,
    citecolor=black,
    urlcolor=blue
]{hyperref}

\newcommand{\E}{\mathbb{E}}

\newcommand{\R}{\mathbb{R}}

\newcommand{\eps}{\varepsilon}

\DeclareMathOperator*{\argmin}{arg\,min}
\DeclareMathOperator*{\argmax}{arg\,max}

\newtheorem{theorem}{Theorem}[section]
\newtheorem{lemma}[theorem]{Lemma}

\newtheorem{assumption}{Assumption}
\newtheorem{definition}{Definition}[theorem]
\newtheorem{proposition}{Proposition}[section]

\newtheorem{corollary}[theorem]{Corollary}

\theoremstyle{remark}

\DeclareSymbolFont{rsfs}{U}{rsfs}{m}{n}
\DeclareSymbolFontAlphabet{\mathscrsfs}{rsfs}

\def\bg{{\boldsymbol g}}

\def\bv{{\boldsymbol v}}
\def\bw{{\boldsymbol w}}
\def\bx{{\boldsymbol x}}

\def\bz{{\boldsymbol z}}

\def\btheta{{\boldsymbol \theta}}

\def\bv{{\boldsymbol v}}

\def\bw{{\boldsymbol w}}

\def\btheta{{\boldsymbol \theta}}

\def\ind{\mathbbm{1}}

\newcommand{\comment}[1]{}

\newcommand{\err}{\textnormal{err}}
\newcommand{\wbt}{\widehat{\btheta}}

\newcommand{\GG}{\texttt{1-GREEDY}\xspace}
\newcommand{\GIFS}{\texttt{GIFS}\xspace}
\newcommand{\AMIP}{\texttt{AMIP}\xspace}
\newcommand{\GAMIP}{\texttt{GREEDY-AMIP}\xspace}
\newcommand{\mysubfig}[3]{%
    \begin{subfigure}[t]{0.32\textwidth}
        \centering
        \IfFileExists{#1}{\includegraphics[width=\linewidth]{#1}}%
            {\fbox{\parbox[c][0.6\linewidth][c]{0.92\linewidth}{\centering\scriptsize Missing figure:\\\detokenize{#1}}}}%
        \caption{#2}
        \label{#3}
    \end{subfigure}%
}

\begin{document}

\runningauthor{Tom Weiner, Eyar Azar, Boaz Nadler}
\twocolumn[
\aistatstitle{A Fast Algorithm for the Most Influential Subset Selection Problem}
\aistatsauthor{Tom Weiner$^*$ \And Eyar Azar$^*$ \And Boaz Nadler}
\aistatsaddress{Weizmann Institute of Science}]
{\renewcommand{\thefootnote}{\fnsymbol{footnote}}\footnotetext[1]{Equal contribution.}}

\begin{abstract}
Robustness to small changes in training data is a key aspect of machine learning model trustworthiness. 
One way to assess such robustness is by the most influential subset selection (MISS) problem.
MISS seeks a subset of $k$ training samples whose removal
yields the largest change to the 
model. 
Several methods have been derived to approximately solve the MISS problem.
Influence-function-based methods are relatively fast but potentially inaccurate.
Greedy methods, such as
\texttt{1-GREEDY}, provide state-of-the-art results but are 
much slower due to multiple model refittings.
We propose greedy influence function screening (\texttt{GIFS}):
an algorithm that combines both approaches. 
At each iteration, \texttt{GIFS} retrains the model only on the top few samples with the highest influence function scores.
We propose data-driven rules for the number of top samples to retain, that still match the accuracy of \texttt{1-GREEDY}.
Theoretically, we prove that under suitable assumptions, 
\texttt{GIFS} recovers the removal set of \texttt{1-GREEDY}, potentially
with much fewer refittings.
Empirically, across several 
datasets, \texttt{GIFS} is
as accurate as \texttt{1-GREEDY} and in several cases 
outperforms
it, while  being one to two orders of magnitude  faster. 
\end{abstract}

\section{Introduction}\label{section:introduction}

Let $\{\bz_i=(\bx_i,y_i)\}_{i\in[n]} \subset
\mathcal X \times \mathcal Y$ be a training set of $n$ labeled samples where
 $\cal X$ is the input space and $\cal Y$ is the response space (discrete or continuous). 
Let $\Theta\subset \mathbb{R}^p$ be a parameter space and 
$\btheta\in\Theta$ 
be the model parameter, 
for example the weights of a predictor $f_\btheta(\bx)$ for the response $y$ at a new input $\bx$. 
Given a loss function $\ell:(\mathcal{X}\times\mathcal{Y})\times\R^p\to\R$, the standard machine learning workflow is to estimate $\btheta$
by empirical risk minimization (ERM), 
\begin{align}
   \label{eq:theta_ERM}
  \wbt \coloneqq \arg\min_{\btheta \in \Theta}
  \Big\{L_n(\btheta)
 + \frac{n\lambda}{2}\|\btheta\|_2^2\Big\},
\end{align}
where $L_n(\btheta)=\sum_{i=1}^n \ell(\bz_i; \btheta)$ is the empirical loss and $\lambda\geq 0$ is a regularization parameter.
For a learned model to be trusted, it should be not only accurate but also robust to small changes in its training set.
Assessing such robustness requires
quantifying how 
individual samples or
groups of samples influence the model and its predictions.
Related questions have been studied in robust statistics for decades, 
both for the effect of a single sample using the influence function \citep{hampel1974influence} 
 and for the detection of influential subsets of samples in linear regression \citep{gray_1984,pena_1995}.
In the context of modern machine learning, this line of research is often referred to as \emph{data attribution} \citep{park2023trak}.

Recent work has shown that deleting a carefully selected small fraction of the training data can substantially change a model's learned parameters or predictions \citep{huang2025approximations,rubinstein2025robustness,bae2024training}. 
In some datasets, removing fewer than $1\%$ of the samples suffice to induce a significant change. 
These findings motivate \emph{robustness auditing}: assessing whether a trained model is robust to few, adversarially chosen sample deletions from its training set \citep{broderick2026_amip_part1}.
Related questions are also studied in algorithmic robust statistics \citep[Chapter~2]{diakonikolas2023algorithmic}.

A key component of robustness auditing is the {\em Most Influential Subset Selection} (MISS) problem \citep{miss_challenges_2024}.
For a subset $S\subset[n]$, let $\widehat\btheta_{-S}$ be the leave-$S$-out estimator, as in \eqref{eq:theta_ERM} but trained on the samples $[n]\setminus S$.
Given a target function (TF) $\phi:\R^p\rightarrow\R$ and an integer $k<n$, the $k$-MISS problem is to find the $k$ samples whose removal changes $\phi(\widehat\btheta)$ the most,
\begin{equation}
S^*
\coloneq
\argmax_{S\subset[n]; |S|=k}
\big(
    \phi(\widehat\btheta)-\phi(\widehat\btheta_{-S})
    \big).
            \label{eq:MISS}
\end{equation}
Common choices of $\phi$ are the model's prediction at one or several instances $\bx$, or a single parameter of the model such as $\phi(\btheta)=\theta_1$.
Formulation \eqref{eq:MISS} seeks to maximally decrease the target function. 
Replacing $\phi$ by $-\phi$ covers  the opposite goal.

An exact solution to \eqref{eq:MISS} can be found by retraining the model 
$\binom{n}{k}$ times, once for each candidate removal set. 
This is computationally intractable already
for small $k$. 
Indeed, even for linear regression,  various problems related to $k$-MISS have been shown to be NP-hard \citep{moitra2022provably,price2022hardness}.
Several approximate solvers for \eqref{eq:MISS} have been proposed. 
Methods based on the influence function (IF) of individual samples \citep{koh2019accuracy,broderick2026_amip_part1} are relatively fast, 
but may fail to output accurate solutions and do not scale well to high dimensions \citep{huang2025approximations}.
A different approach, not IF based, is to greedily seek samples to remove that would have the most effect. For example, the iterative scheme 
\texttt{1-GREEDY} \citep{kuschnig_greedy}.
At each iteration removes a single sample from the training set, the one which yields the largest change when the model is retrained without it.
Empirically, \GG is often more accurate than IF-based methods \citep{miss_challenges_2024, huang2025approximations}, but much slower because it performs $O(kn)$ model retrainings.

In this work we make the following contributions towards solving the $k$-MISS problem \eqref{eq:MISS}: 
(i) {\em Methodological:} we propose Greedy Influence Function  Screening (\texttt{GIFS}), 
a fast hybrid method that  combines the best of IF-based and greedy approaches.
At each iteration, \texttt{GIFS} computes the influence scores of all
current training samples.
 Then it considers for removal only 
the $m\ll n$ samples with the highest scores, each time removing one (or more) of them.
A key aspect of \GIFS is its ability to compute solutions to \eqref{eq:MISS} that are as good as, if not better, than those found by \GG, at orders of magnitude faster runtimes. 
We illustrate this empirically
and provide 
theoretical support for it. 
(ii) \emph{Theory and complexity analysis}: 
we prove that under suitable assumptions, even though \GIFS considers only a fraction of the samples for removal, it nonetheless selects the same samples as \texttt{1-GREEDY},
see Corollary \ref{corollary:gifs_sucess_condition}.
We complement this theoretical result by a  complexity analysis of \texttt{GIFS}. 
It shows that under common learning scenarios, \texttt{GIFS} requires markedly fewer operations than \texttt{1-GREEDY}.  Somewhat counterintuitively, in high dimensional settings, removing more than one sample at each iteration is in general faster; 
{
        (iii) \emph{Data-driven rule for parameter selection}:       
        we propose two data-driven rules to estimate a suitable value for the pool size $m$. We also empirically verify that they both perform well in terms of accuracy and runtime. 
        (iv) \emph{Empirical evaluation}: 
        we compare \GIFS to IF-based methods and to \GG on a broad set of synthetic and real-world regression and classification datasets, via models ranging from ordinary-least-squares (OLS) and logistic regression to ReLU networks and convolutional networks. In Appendix 
\ref{subsection:comparison_to_unrolling} 
        we also compare
        \GIFS to the approximate-unrolling method \texttt{SOURCE} \citep{bae2024training}. 
        Across all experiments, 
        \GIFS found better solutions to \eqref{eq:MISS} than IF-based methods, often matching or improving those found by \GG, while being much faster.

\paragraph{Notation}
For a vector $\bv\in\R^p$, let  $\|\bv\|_1$ and $\|\bv\|_2$ be its
$\ell_1$ and $\ell_2$ norms, respectively.
For a matrix $A\in\R^{p\times p}$, we denote its spectral norm by $\|A\|$.

\section{
Previous Works
}
\label{sec:miss}
 
In this section we briefly describe two main methods to solve the $k$-MISS problem \eqref{eq:MISS}, most relevant to our work.
The first is based on influence functions \citep{hampel1974influence, cook1980characterizations},
whereas the other is an iterative greedy scheme that uses multiple model retrainings.
A detailed review of these and several other methods, as well as of related problems, appears in Appendix \ref{appendix:miss_methods}.

\subsection{Influence-Based MISS Solvers}
\label{subsection:influence_based_approximations}

Let $\wbt_{-i}$ denote the leave-one-out ERM estimator obtained after removing the $i$-th sample from the training set.
Given a target function $\phi(\cdot)$, 
the 
{\em influence-score} of the $i$-th sample,
denoted $\psi_i$, approximates the
removal effect $\phi(\wbt)-\phi(\wbt_{-i})$.
Concretely, assuming that the Hessian $H=\nabla_{\btheta}^2L_n(\wbt)+n\lambda I$ is invertible
and that $\phi$ is continuously differentiable,
$\psi_i$ is given by
\begin{equation}
\label{eq:inf_score}
\psi_i
\coloneqq
-\nabla_\theta \phi(\wbt)^\top H^{-1}
\nabla_\theta \ell(\bz_i;\wbt).
\end{equation}
More generally, for a subset $S$ of size $k$, 
the leave-$S$-out removal effect 
$\phi(\widehat\btheta)-\phi(\widehat\btheta_{-S})$
is approximated by the sum of the corresponding IF scores, 
$\sum_{i\in S} \psi_i$.

Leveraging this IF-based additive approximation, 
\citet{broderick2026_amip_part1} proposed
\AMIP. 
It approximates the solution of
\eqref{eq:MISS} by taking the $k$ samples with the largest $\psi_i$.
In low dimensional settings, \AMIP is relatively fast. However, it may produce suboptimal solutions.
Even for OLS, the joint effect of removing several samples can deviate substantially from the sum
of the individual effects \citep{guu2023simfluence}.
\citet{huang2025approximations} proposed \GAMIP, a more accurate but slower 
variant. 
At each iteration $0\leq t < k$, 
\GAMIP computes the IF-scores of all current training samples with respect to the current estimate $\wbt^{(t)}$, removes from the training set the sample with the largest $\psi_i$, 
and refits the model to $\wbt^{(t+1)}$. Section~\ref{subsection:computational_complexity} below presents a complexity analysis of \AMIP and \GAMIP.

\subsection{The \texttt{1-GREEDY} Method}
\label{subsection:1-greedy}
\citet{kuschnig_greedy} proposed \texttt{1-GREEDY}, an iterative 
greedy
method that removes one sample at each iteration.
Starting with $S=\emptyset$, at each iteration $t=0,1,\ldots,k-1$, 
the model is retrained $n-t$ times, 
each time 
excluding $S$ and one of the current training samples. 
Then the 
sample with the largest change $\phi(\wbt_{-S}) - \phi(\wbt_{-S\cup\{i\}})$ is added to the set $S$ and removed from the training set. 
Empirically, \texttt{1-GREEDY} 
delivers
state-of-the-art performance on multiple datasets, see 
\citet{miss_challenges_2024, huang2025approximations}. 
In particular, it is the only scheme 
shown to remain stable for all failure models considered by \citet{huang2025approximations}.
However, this accuracy comes at a high computational cost. 
To approximate the solution of the $k$-MISS problem \eqref{eq:MISS}, \texttt{1-GREEDY}
performs $\Theta (k n)$ model refittings. 
In practical settings this may be computationally infeasible.

\subsection{Computational Complexity}
\label{subsection:computational_complexity}

In this section we analyze the complexity of
\AMIP, \GAMIP and \GG. The two key operations of these methods are calculating the IF-scores of $n-t$ samples and computing the ERM solution
\eqref{eq:theta_ERM} on $n-t$ samples, 
for $0\leq t<k$. We denote the 
computational cost of these operations by
$F(n-t)$ and $R(n-t)$, respectively.
Throughout this section we assume that $k\ll n$, and approximate these by $F(n)$ and 
$R(n)$. 

We start with  $F(n)$. 
Specifically, by \eqref{eq:inf_score}, calculating all IF-scores requires forming and inverting
the $p\times p$ Hessian $H$, computing the $n$ gradients
$\nabla_\theta \ell(\bz_i;\wbt)\in\R^p$, 
and their $n$ inner products with $H^{-1}\nabla_\theta\phi$. 
Hence, $F(n) \approx C_{\text{\tiny IF}}(p^3 + np^2)$. 
The multiplicative factor 
$C_{\text{\tiny IF}}$, while implementation dependent, is in general $O(1)$. 
For example, inverting the matrix $H$ via an LU-decomposition \citep{khabou2013lufactorization}, 
 introduces a factor of $8/3$. Still, exact computation of IF-scores is expensive in high dimensions. Scalable approximations with complexity $O(np)$, that do not 
 construct the Hessian, have been developed, see Appendix~\ref{appendix:accelerating_if}.

Next, we analyze the cost $R(n)$ of model retraining. Solving the ERM problem \eqref{eq:theta_ERM} is often performed via Gradient Descent (GD) or a variant thereof.
As each GD step computes the $n$ individual gradients 
$\nabla_\theta \ell(\bz_i; {\btheta})\in \mathbb{R}^p$, then $R(n)= C_{\text{\tiny ERM}} np$, 
where $C_{\text{\tiny ERM}}$ is the product of the number of GD iterations and the multiplicative factor in computing the gradients (which we assume is $O(1)$). 
In the context of greedy methods, Eq. \eqref{eq:theta_ERM}
is refitted after removing only one or few samples. Hence, each refit 
can be initialized at the current
estimate rather than from scratch. 
Although the number of GD iterations to convergence may depend on the samples removed, for simplicity we assume it is constant across the candidate refits.
Empirically, for various datasets, only $O(10)$ GD iterations were needed to converge,
see Appendix~\ref{appendix:warm_start_verification}. 

Equipped with the expressions for $F(n)$ and $R(n)$ we now analyze the complexity of the various methods. 
Recall that \AMIP  computes the $n$ IF-scores once and selects the $k$ samples with the highest scores.
Hence, its cost is $F(n)$. 
The complexity of 
\GAMIP
is $\Theta(k(F(n)+R(n)))$, as it recomputes all IF-scores at each of the $k$ iterations.
Finally, the complexity of \GG is
\begin{equation}
\text{T}_{\text{\tiny 1G}} = \sum_{t=0}^{k-1}
{
    (n-t)R(n-t-1)
}
=
\Theta\left(knR(n)\right),
\label{eq:1g_runtime}
\end{equation}
where the final expression assumes $k\ll n$.

Let us compare the runtime of \GAMIP and 
\GG
in a setting with $n\gg p$.
In this case, $F(n)/nR(n) = C p/n \ll 1$. 
Hence, the less-accurate \GAMIP would be much faster than the more-accurate greedy scheme. 
This runtime gap between
$k\left(F(n)+R(n)\right)$ and $knR(n)$ is precisely what our method targets.

{
\begin{algorithm}[t]
\caption{\texttt{GIFS}}
\label{algorithm:GIFS}
\begin{algorithmic}[1]
\State \textbf{Input}: dataset $\{(\bx_i, y_i)\}_{i=1}^n$, 
target function $\phi(\cdot)$, budget $k$,
       pool size $m$, removal size $c$.
\State \textbf{Initialize}: $S^{(0)} \leftarrow \emptyset$
\For{$t=0,\dots,\lceil k/c\rceil-1$}
    \State \textbf{Fit}: estimate $\widehat\btheta_{-S^{(t)}}$ on $[n]\setminus S^{(t)}$.
    \State \textbf{Score}: compute $\psi_i$ via \eqref{eq:inf_score} for all $i \notin S^{(t)}$.
    \State \textbf{Screen}: let $\mathcal{M}$ hold the top $m$ scores.
    \State Let  $c^{(t)}=\min\{c,\,k-|S^{(t)}|\}$.
    \For {each subset $C\subseteq\mathcal{M}, |C|=c^{(t)}$}
        \State Refit $\widehat\btheta_{-S^{(t)}\cup C}$
        \State Compute
               $\Delta_C =\phi(\widehat\btheta)-\phi(\widehat\btheta_{-S^{(t)}\cup C}).$
    \EndFor
    \State \textbf{Select}: $S^{(t+1)} = S^{(t)}\cup\argmax_{C}\Delta_C$
\EndFor
\State \textbf{Return}: $S^{(\lceil k/c\rceil)}$
\end{algorithmic}
\end{algorithm}
}

\begin{figure*}[t]
  \begin{center}
    \includegraphics{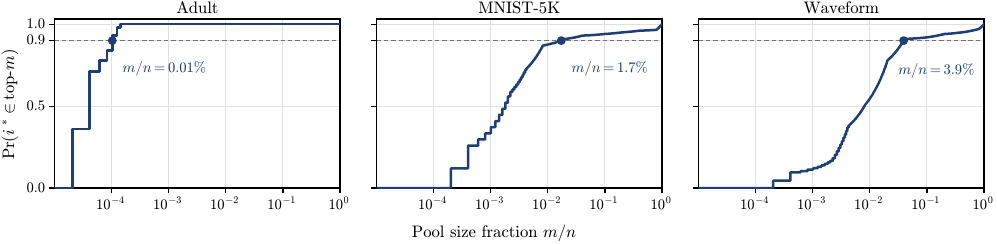}
  \end{center}
  \caption{
  Fraction of cases in which the most influential sample $i^*$ (the sample removed by \GG) is among the top-$m$ IF-scores, as a function of $m/n$, pooled over all removal steps for $50$ (Adult) or $60$ (MNIST-5K, Waveform) test samples.
  The dot marks where the fraction first reaches $0.9$ (dashed line).
  }
\label{figure:cdf_pdf_1g_within_topm}
\end{figure*}

\section{The \texttt{GIFS} Algorithm}
\label{section:gifs}

We propose Greedy Influence Function Screening (\texttt{GIFS}): an iterative algorithm that bridges the fast but potentially 
inaccurate %
\AMIP and the more accurate but costly \texttt{1-GREEDY}. 
The input to \texttt{GIFS} is the training set 
$\{(\bx_i,y_i)\}_{i=1}^n$, the full-sample  estimator $\wbt$, the number of samples to be removed $k$, 
and two tuning parameters $m$ and $c$. 
As outlined in Algorithm \ref{algorithm:GIFS}, each iteration $t=0,1,\ldots, \lceil k/c\rceil-1$
of \texttt{GIFS} consists of three steps: (i) {\em IF calculations:} 
compute 
the individual influence scores \eqref{eq:inf_score} of all $n-tc$ current training samples;
(ii) 
{\em Sample screening:}
keep only the top $m$ samples with the highest scores;
(iii) {\em Greedy sample removal:} retrain the model $\binom{m}{c}$ times, each time excluding a subset of $c$ samples from the top $m$. 
Finally, \texttt{GIFS} removes from the training set the subset of $c$ samples with the largest exact removal effect on the target function and updates $\wbt$ accordingly.

As described above, \texttt{GIFS} has two tuning parameters. 
The integer $m$ sets the pool size of candidate samples for removal, 
whose exact removal effect is computed. 
The choice of $m$ comes with a trade-off of accuracy vs. speed. With a large value of $m$, the most influential sample is likely to be within the candidate pool. However, for \GIFS to be significantly faster than \GG, a small value $m \ll n$ is required. 
The fact that indeed a small $m$
can suffice is motivated by the following empirical observation: 
Even though in general $\psi_i$ may be a poor approximation to $\phi(\btheta) - \phi(\btheta_{-i})$, yet
the most influential samples typically have high IF-scores \citep{koh2019accuracy,rubinstein2025rescaled}. 
Figure~\ref{figure:cdf_pdf_1g_within_topm} illustrates this for the subset-removal counterfactual evaluation of Section~\ref{section:experiments}, where samples are removed to flip the prediction on a test sample.
For two-layer ReLU networks on MNIST-5K and Waveform, the most influential sample (the one removed by \GG) is among the top $4\%$ of IF-scores in over $90\%$ of the cases.
For logistic regression on Adult, it is always among the top $7$ of $48{,}792$.
Hence, a small pool suffices, even though the IF-scores themselves are only approximate.

The second parameter is the number of samples removed by \GIFS at each iteration: 
$c=1$ is similar to \texttt{1-GREEDY}, 
removing one sample at a time, whereas with $c=2$ or $c=3$, \GIFS removes pairs or triplets. 
When $m\ll n$, checking all such pairs or triplets is still computationally feasible. Moreover, 
while somewhat counter-intuitive, 
as discussed next it may in fact be computationally beneficial to 
choose $c>1$. 

We denote by \texttt{GIFS(m,c)} the algorithm with pool size $m$ and combination size $c$. Note that the parameters $(m,c)$ define a family of $k$-MISS algorithms that interpolate between IF-based and fully greedy approaches. Specifically, \texttt{GIFS(1,1)} is identical to \GAMIP, whereas \texttt{GIFS(n,1)} corresponds to \texttt{1-GREEDY}.

\subsection{Complexity Analysis of \texttt{GIFS}}\label{subsection:runtime_analysis}

Let $\text{T}_{\mbox{\tiny GIFS}}$ be the time complexity of \texttt{GIFS} in solving the $k$-MISS problem \eqref{eq:MISS}. Using the notation introduced in Section~\ref{subsection:computational_complexity} and assuming $k\ll n$, 
\begin{eqnarray}
\text{T}_{\mbox{\tiny GIFS}} & = & \sum_{t=0}^{\lceil k/c\rceil-1}
\left({
	F(n-tc)+ 					\tbinom{m}{c}  
    R(n-tc-c)
		}\right) \nonumber \\
& = &  \Theta\left(
    \frac{k}{c}\bigg(F(n)+\binom{m}{c}  R(n)\bigg)
\right).
\label{eq:gifs_runtime}
\end{eqnarray} 
The  speedup of \texttt{GIFS} over \texttt{1-GREEDY} is  the ratio of \eqref{eq:1g_runtime} to \eqref{eq:gifs_runtime},
\begin{align}
\frac{\text{T}_\text{1G}}{\text{T}_\text{GIFS}}
\approx
\frac{knR(n)}{\frac{k}{c}\left(\alpha R(n)+ \binom{m}{c} R(n)\right)}
=
\frac{cn}{\alpha+\binom{m}{c}},
    \label{eq:gifs_speedup_factor}
\end{align}
where  $\alpha = F(n)/R(n)$.
For $c=1$, whereby \texttt{GIFS} considers only single sample removals, \eqref{eq:gifs_speedup_factor} reduces to $\frac{n}{\alpha+m}$. 
Thus, the speedup factor is dominated by
$n / \max(\alpha,m)$. 

Let us analyze the behavior of the factor $\alpha$. 
By the analysis of 
Section~\ref{subsection:computational_complexity},
\begin{align}
\alpha
\approx
\frac{C_\text{\tiny IF}(p^3+np^2)}{C_\text{\tiny ERM}np}
=
\frac{C_\text{\tiny IF}}{C_\text{\tiny ERM}}\left(\frac{p^2}{n}+p\right),
\label{eq:runtime_alpha_scaling}
\end{align}
where the fraction $\frac{C_\text{\tiny IF}}{C_\text{\tiny ERM}}\ll 1$. 
{
In our experiments, over many datasets and 
models, 
this ratio was indeed small. 

Given the expression \eqref{eq:runtime_alpha_scaling} for $\alpha$, 
the speedup of \GIFS over \GG,  given by \eqref{eq:gifs_speedup_factor},
exhibits different behaviors depending on the dimension $p$ and sample size $n$. 
In low dimensional settings, with say $p\leq 10$,  and $n>p^2$, the corresponding value of $\alpha$ is typically $\alpha \leq 1$. 
In this case, the speedup 
is determined by the ratio $n/m$.
In contrast, in a high dimensional setting where $p\gg 1$ (but say $n>p$), $\alpha$ may be quite large in which case the speedup is proportional to $n/\alpha$.  
{For example, for a medium-sized dataset with $n=10^4$ and $m=\alpha=50$,
Eq.~\eqref{eq:gifs_speedup_factor} predicts a $100\times$ speedup of \GIFS over \GG.}
Such speedups and the predicted behavior above are illustrated empirically in
Section \ref{section:experiments}.

Next, we analyze the speedup for different values of $c$. Interestingly, 
the dependence on $c$ of \eqref{eq:gifs_speedup_factor} is not monotone: larger values of $c$ can lead to larger or smaller speedups. Fix $m<n$ and consider two \texttt{GIFS} variants, one with $c=c_1$ and the other with $c=c_2$ where $c_1<c_2<m$. 
From \eqref{eq:gifs_runtime}, 
the speedup factor of the second variant is greater than 
the first one if
\begin{equation}
\alpha > \frac{c_1\binom{m}{c_2}-c_2\binom{m}{c_1}}{c_2-c_1}.
\label{eq:alpha_condition}
\end{equation}
Consider a setting where $F(n)$ has a much higher complexity compared to $R(n)$, say $p^2\gg n$, leading to large values of $\alpha\gg1$ according to \eqref{eq:runtime_alpha_scaling}. Then removing more samples at each iteration of \texttt{GIFS} can be overall \emph{faster} despite the larger number of ERM model refits. 
For example, for $c_1=1,c_2=2$, \eqref{eq:alpha_condition} reads $\alpha>\frac12m^2-\frac52m$; namely, for a pool size of say $m=10$, 
for any $\alpha>25$ it is overall faster to remove $c=2$ samples at each iteration rather than just one.

\section{Theoretical Results}\label{section:theoretical}

We derive guarantees for \texttt{GIFS} with $c=1$, establishing conditions under which it removes precisely the same $k$ samples as \texttt{1-GREEDY}. 
We emphasize that matching \texttt{1-GREEDY} is not the objective in itself, 
as \texttt{1-GREEDY} is a heuristic that outputs an approximate solution to \eqref{eq:MISS} and in general not its global optimum. 
Theoretical analysis of this agreement is nonetheless valuable for two reasons. 
First, \texttt{1-GREEDY} is a primary benchmark with empirical state-of-the-art results for solving $k$-MISS \eqref{eq:MISS}.
Second, our results imply that \GIFS can recover the same set of \GG, 
but potentially with substantially fewer model refittings.
Indeed, Section~\ref{section:experiments} and Appendix~\ref{appendix:additional_experimental_results} illustrate this empirically. Over a variety of datasets, 
with a pool size $m\ll n$, \GIFS
solutions coincide with those of
\GG, with runtime speedups around 10-100.

\subsection{Exact Screening Success Condition}

For a given $\widehat\btheta$, 
let $\Delta_i := \phi(\wbt) - \phi(\wbt_{-i}) 
$ be the exact effect of removing sample $i$ from the training set. 
In its first iteration,  \GG selects the most influential sample
among all $n$ training instances,
$i^* \coloneqq \arg\max_{i \in [n]} \Delta_i$.
In contrast, \GIFS restricts exact evaluation to the $m$ samples with the highest IF scores and selects the one with the largest exact 
removal effect.
Here, we derive a deterministic condition under which the sample selected by \GIFS for removal is precisely $i^*$.

Let $\{\psi_i\}_{i=1}^n$ be the $n$ IF-scores and
let $\psi_{(1)} \geq \psi_{(2)} \geq \cdots \geq \psi_{(n)}$ denote their order statistics.
For the samples selected by \GG and
\GIFS to be uniquely defined, 
we assume that all 
$\Delta_i$ and $\psi_i$
are distinct.
Under this assumption,  \texttt{GIFS} will remove the same sample as \texttt{1-GREEDY}
if and only if 
$\psi_{i^*} \geq \psi_{(m)}$.
The next lemma states a sufficient condition for this to hold, in terms of the
approximation error,
\begin{equation}
\err_i = \Delta_i-\psi_i.
\label{eq:error}
\end{equation}

\begin{lemma}[Exact Screening Condition]
\label{lem:screening}
If
$
\psi_{(1)} - \psi_{(m)} > 2 \max_{i \in [n]} |\err_i|,
$
then the most influential sample $i^*$ is guaranteed to be contained within the top-$m$ samples with highest IF-scores. 
\end{lemma}
More generally, let $S^{(t)}$ denote the samples removed prior to iteration $t$, and let $\Delta_i^{(t)}$, $\psi_i^{(t)}$, and $\err_i^{(t)}$ denote the corresponding quantities over the remaining training samples.
A sufficient condition for agreement of \GIFS with \texttt{1-GREEDY} at all iterations, is that 
\[
\psi_{(1)}^{(t)} - \psi_{(m)}^{(t)} > 2 \max_{i \notin S^{(t)}} |\err_{i}^{(t)}|, \quad \forall t\in\{0,1,\ldots,k-1\}.
\]
These errors depend on the estimator $\wbt_{-S^{(t)}}$, which is updated along the iterations. As we develop below, this motivates {\em uniform} control of the approximation error over 
all $\btheta$ in a suitable domain.

\subsection{
Uniform Approximation Error Bound
}\label{subsection:bounding_the_taylor_remainder}
To uniformly bound the error  
\eqref{eq:error}, we impose regularity conditions similar to \citet{giordano2019swiss}. 
First, let us introduce the weighted-ERM estimator.
For a weight vector $\bw\in[0,1]^n$, define 
\[
\wbt(\bw)\coloneqq \arg\min_{\btheta\in\Theta}
\left\{\sum_{i=1}^n w_i\ell(\bz_i;\btheta)+\frac{n\lambda}{2}\|\btheta\|_2^2\right\}.
\]
Assume that  $\Theta \subset \mathbb{R}^p$ is a convex domain
such that 
$\wbt(\bw)\in\Theta$ for all 
vectors $\bw\in[0,1]^n$ with 
$\left\|\bw\right\|_1 \geq n-k$. %
This includes all estimators obtained after removing up to $k$ training samples.
The gradient and Hessian of the individual loss for sample 
$\bz_i = (\bx_i, y_i)$ are denoted as 
$\bg_i(\btheta) = \nabla_{\btheta} \ell(\bz_i; \btheta)\in\R^p$ 
and $H_i(\btheta) = \nabla^2_{\btheta} \ell(\bz_i; \btheta)\in\R^{p \times p}$, respectively.
The empirical $p\times p$ Hessian matrix over the $n$ training samples is
\begin{equation}
H(\btheta) =  \nabla^2 L_n({\btheta})+n\lambda I = \sum_{i=1}^n H_i(\btheta)+n\lambda I. \nonumber
\end{equation}
Assumptions \ref{as:smooth_loss}-\ref{as:H_lipschitz} below are similar to standard smoothness and invertibility conditions used by \citet{giordano2019swiss}; here they apply to the regularized objective.

\begin{assumption}[Smoothness of the loss function]
    \label{as:smooth_loss}
    For all $\btheta \in\Theta$, 
and for all $\bz\in\mathcal X\times \mathcal Y$, 
the loss function $\ell(\bz; \btheta)$ 
is twice differentiable with respect to $\btheta$. 
\end{assumption}

\begin{assumption}[Non-degeneracy of the empirical Hessian]
    \label{as:H_inv}
    For all $\btheta \in \Theta$, the Hessian $H(\btheta)$ is non-singular,
with
$
\sup_{\btheta \in \Theta} n\cdot \left\| H(\btheta)^{-1} \right\| \le C_\mathrm{op} < \infty.
$
\end{assumption}
Regularization allows Assumption~\ref{as:H_inv} to hold also in overparameterized settings 
with $p>n$, where $\nabla^2_{\btheta} L_n(\btheta)$ is non-invertible since its rank is at most $n$ and hence .
Moreover, if $\nabla^2_{\btheta} L_n(\btheta) \succeq 0$ for all $\btheta\in\Theta$, 
as is the case for convex losses, then Assumption~\ref{as:H_inv} holds with $C_{\mathrm{op}}\leq 1/\lambda$.

\begin{assumption}[Local Lipschitz continuity of the Hessian]
    \label{as:H_lipschitz}
In a neighborhood of size $\rho > 0$ 
around the full-sample minimizer $\wbt$, the Hessian satisfies a uniform Lipschitz condition.
There exists a constant $L_H > 0$, such that
for all $\| \btheta - \wbt \|_2 \le \rho$:
\[
\frac{1}{\sqrt{n}} \bigg\| \sum_{i=1}^n \left(H_i(\btheta) - H_i(\wbt) \right) \bigg\| \le L_H \| \btheta - \wbt \|_2 
\]
\end{assumption}

\citet{giordano2019swiss} derive bounds for general weight vectors $\bw$, and hence bound weighted sums of gradients and Hessians in entry-wise $L_1$ norms.
In contrast, \GIFS with $c=1$ removes one sample at a time, so only leave-one-out weight vectors are needed.
The next assumption therefore bounds the gradient and Hessian of each sample separately, in the Euclidean and operator norms.
For OLS, this yields a better dependence on the dimension, see Appendix~\ref{appendix:ols_specialization}.
For a closely related condition, see  Assumption 2 in \citep{rubinstein2025rescaled}.
\begin{assumption}[Uniform boundedness of individual gradients and Hessians]
    \label{as:ub_grad_H}
There exist $\delta_g, \delta_H \ge 0$ such that, for all $i\in [n]$, 
\[
\sup_{\btheta \in \Theta}
\frac{1}{n} \left\| \bg_i(\btheta) \right\|_2 \le \delta_g, \quad
\sup_{\btheta \in \Theta} \frac{1}{n} \left\| H_i(\btheta) \right\| \le \delta_H.
\]
\end{assumption}
\begin{assumption}[Smoothness of the target function]
\label{as:smooth_tf}
    Both the TF $\phi: \mathbb{R}^p \to \mathbb{R}$ and its gradient are Lipschitz continuous with constants $B_\phi$ and $L_\phi$, respectively, 
\begin{align}
    &|\phi(\btheta_1) - \phi(\btheta_2)| \le B_\phi \| \btheta_1 - \btheta_2 \|_2, \nonumber \\
&\| \nabla_\btheta \phi(\btheta_1) - \nabla_\btheta \phi(\btheta_2) \|_2 \le L_\phi \| \btheta_1 - \btheta_2 \|_2. \nonumber
\end{align}

\end{assumption}

The next result provides a bound on $\max_{i \in [n]} \big|\err_i^{(t)}\big|$. 
\begin{theorem}[Approximation error bound]   
\label{thm:remainder_bound}
For each $t = 0,\ldots,k-1$ in the 
\GIFS
procedure, under Assumptions \ref{as:smooth_loss}-\ref{as:smooth_tf}, 
if 
$\delta_g \leq \rho C_{\mathrm{op}}^{-1}/k$ and 
$ \left(\delta_H +\delta_g L_H C_\mathrm{op}/ \sqrt{n}\right) \leq C_{\mathrm{op}}^{-1}/2k$,
then 
\begin{align}
&\max_{i \in [n]} \big|\err_i^{(t)}\big|
\leq 4C_{\mathrm{op}}^2 \delta_g \times \nonumber\\
&\ \ \ \ \left(L_\phi \delta_g + 2B_\phi (t+1)
\left(\delta_H + \delta_g L_H C_\mathrm{op}/ \sqrt{n}\right) \right).
\label{eq:approx_err_ub}
\end{align}
\end{theorem}
The bound in \eqref{eq:approx_err_ub} grows linearly with 
$t$.
This is because the proof compares the Hessians at iteration $t$ to the full-sample Hessian $H(\wbt)$, from which they differ by at most $t+1$ removed samples and by a parameter change of at most $(t+1)\delta_g C_{\mathrm{op}}$; see Lemmas~\ref{lemma:small_param_change} and~\ref{lemma:Haessian_diff} in Appendix~\ref{app:proof_remainder_bound}.

Prior work has derived bounds for related influence-function approximation errors. Specifically, \citet{koh2019accuracy} and \citet{rubinstein2025rescaled} bounded the discrepancy between exact Newton steps and IF-based approximations. 
More closely related to our setting
are bounds derived in 
\citet{giordano2019swiss}. 
The authors
consider a different 
requirement in their Condition 1 --- bounds for weighted sums of gradients and Hessians, over all vectors $\bw$ in a suitable subset. 
In contrast, we bound leave-one-out errors along the sequence of estimators $\wbt^{(t)}$ computed by \GIFS. This requires controlling the Hessian around each of these estimators, see Lemma~\ref{lemma:Haessian_diff} in Appendix~\ref{app:proof_remainder_bound}.
In Appendix \ref{appendix:ols_specialization}, we show that for OLS, our analysis yields a tighter asymptotic bound
on $\err_i^{(t)}=\Delta_i^{(t)} - \psi_i^{(t)}$,  particularly in high dimensions.

The following corollary is 
the key result of our analysis, proving that under suitable conditions \GIFS and \GG return the same removal set. It is an immediate consequence of Theorem \ref{thm:remainder_bound} and Lemma \ref{lem:screening}.
\begin{corollary}\label{corollary:gifs_sucess_condition}
    Under the conditions of Theorem \ref{thm:remainder_bound}, if 
    for all iterations $t=0,\ldots,k-1$, 
\begin{eqnarray}
\psi_{(1)}^{(t)} - \psi_{(m)}^{(t)} & > & 8C_{\mathrm{op}}^2 \delta_g \times \Big( L_\phi \delta_g +  \label{eq:ub_cor}
\\
& & 
2B_\phi (t+1)
\left(\delta_H + \delta_g L_H C_\mathrm{op}/ \sqrt{n}\right) 
\Big),
    \nonumber
\end{eqnarray}
then \GIFS and \GG remove the same $k$ samples. 
\end{corollary}
By Corollary \ref{corollary:gifs_sucess_condition}, a small pool size $m$ can suffice when 
the gap between the leading IF scores is large relative to the error bound on the right-hand side of \eqref{eq:ub_cor}. 
In contrast, smaller gaps
may require a larger pool size to guarantee agreement of \GIFS and \GG.

{

\section{Choosing the Pool Size $m$}
\label{section:adaptive_rule}

A suitable pool size $m$ is crucial for the success and speed gains of \GIFS. Even when Assumptions \ref{as:smooth_loss}-\ref{as:smooth_tf} hold, the constants appearing on the right hand side of Eq. \eqref{eq:ub_cor}
are seldom known in practice.
Hence, Corollary \ref{corollary:gifs_sucess_condition}
cannot be directly used to set a value for $m$.
Thus, we propose two data-driven rules for choosing the pool size $m$. 
It suffices to run one of these rules once before the start of the $k$ \GIFS iterations. 

Both rules have a common structure. 
First, all IF scores $\psi_i$ are computed. Next, a subset $S_0$ of training samples is selected,
and the model is refitted with each
$i\in S_0$
removed. The largest observed
approximation error is 
computed, $E_0 = \max_{i\in S_0} |\Delta_i - \psi_i|$. 
This quantity is used as a proxy for
$\max_i |\err_i|$ in Lemma~\ref{lem:screening}.
Accordingly, return the smallest $m$ that satisfies
\begin{equation}
\psi_{(1)}-\psi_{(m)} \,>\, 2 E_0.
\label{eq:empirical_gap_condition}
\end{equation}
\paragraph{Uniform sampling.}
For some $\delta\ll1$,
the set $S_0$ contains $n\delta$
samples chosen uniformly at random from the training set. 
The value $m$ is set according to \eqref{eq:empirical_gap_condition}.
One limitation of this approach is it
uses $\delta$ as a fixed hyperparameter to determine the set $S_0$.
Moreover, a random subset may miss the samples with the largest errors, in which case $E_0$ underestimates $\max_i|\err_i|$ and the selected $m$ is too small.
This motivates us to propose a second rule which is adaptive.

\begin{figure}[t]
  \begin{center}
    \includegraphics{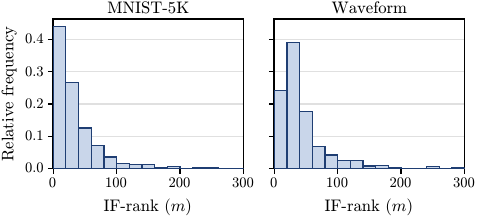}
  \end{center}
  \caption{Histogram of the rank of the IF-score of samples at which the largest approximation error occurred. Results for the MNIST-5K (left) and Waveform (right) datasets detailed in Section~\ref{section:experiments}. }
\label{figure:if_score_vs_apprx_error}
\end{figure}

\begin{figure*}[t]
  \begin{center}
    \includegraphics{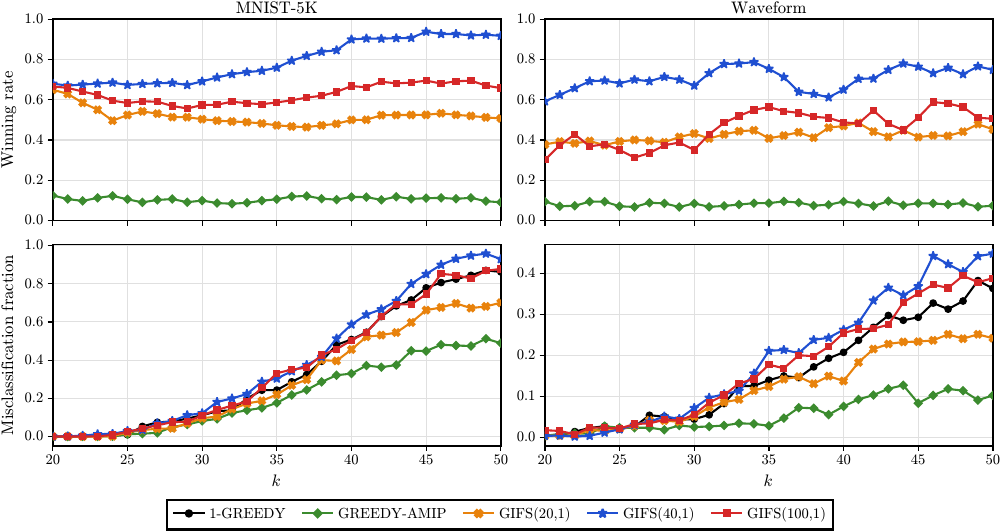}
  \end{center}
  \caption{
  Comparison of \GIFS, \GAMIP and \GG on MNIST-5K (left) and Waveform (right). Top row is the winning rate vs. set size $k$. 
  Bottom row is the misclassification rate of the updated model (after $k$ sample removals) on the given test sample. 
   For $k<20$ (omitted), \texttt{GIFS} and \texttt{1-GREEDY} nearly overlap. 
 }
\label{figure:gifs_vs_greedy_real_datasets}
\end{figure*}

\paragraph{Largest IF-scores.}
This rule is more complex.
 It iteratively computes the error \eqref{eq:error} only on samples with large IF-scores, until a certain condition is satisfied. 
Formally, fix a small initial pool $m_{\min}$, 
say $m_{\min}=5$, and a cap $m_{\max}=\delta n$ for some $\delta>0$. 
Starting from $m= m_{\min}$, 
refit the model after removing each of the current top-$m$ samples, 
set $E_0 = \max_{i\leq m}|\err_i|$, 
and use Lemma~\ref{lem:screening} to compute
\[
m' \;=\; \min\big\{\,\tilde m \;:\; \psi_{(1)}-\psi_{(\tilde m)} > 2 E_0 \,\big\}.
\]
If $m'\leq m$ the current pool satisfies \eqref{eq:empirical_gap_condition}  and the scheme returns $m$. 
Otherwise, update $m=\min(m',m_{\max})$ and repeat.
Proceed iteratively until the above condition holds or $m$ reaches $m_{\max}$.

This adaptive rule is motivated by 
the empirical observation that 
the samples with largest approximation errors often have  relatively high IF-scores, see for example Figure~\ref{figure:if_score_vs_apprx_error}. Here, with a training set of size $n=5000$, the sample with largest error $|\Delta_i - \psi_i|$
typically has an IF-score within the top-100 IF values.   
Specifically, it was among the top-100 samples ($2\%$) in over $90\%$ of the cases, and among the top-200 ($4\%$) in over $99\%$. Hence, by evaluating the samples with the highest IF-scores, this rule is less likely than uniform sampling to underestimate the maximal error.
}

\section{Experiments}\label{section:experiments}

We compare \GIFS to several other solvers for the $k$-MISS problem, 
across a 
variety of 
regression and classification datasets and  models, ranging from OLS to ReLU and convolutional NN. Due to space constraints, 
we present only two
multi-class datasets: MNIST (10 classes) \citep{mnist_1998} and Waveform Database Generator (3 classes) \citep{waveform_1984}.
 For both datasets, we use a two-layer ReLU network
trained by GD with cross-entropy loss.
Additional datasets and results appear in Appendix~\ref{appendix:additional_experimental_results}.

{
As done by \citet{miss_challenges_2024}, we uniformly sample $n=5000$ instances from the original MNIST training set, while preserving the class proportions, and denote the resulting dataset by MNIST-5K. Additional results for the full MNIST dataset appear in Appendix~\ref{subsection:additional_datasets}.}

All compared methods aim to maximize the $k$-MISS objective in \eqref{eq:MISS}. 
The target function $\phi(\cdot)$ is the predicted logit on an independent test sample. Namely, the goal is to decrease the probability of the label assigned to this test sample by the full ERM solution. Hence, eventually this would lead to a model which predicts a different label for this test sample. This setting is known as a subset-removal counterfactual evaluation \citep{bae2024training}.  
For each dataset, we compare \GIFS, \GG and \GAMIP on the same 60 randomly selected test samples distributed equally across classes. Each test sample defines a separate $k$-MISS problem.

\begin{table*}[t]
  \caption{Runtime comparison of different k-MISS approximations.
  For each method we report the time it took to compute all the IF-scores,
  the time spent in model refittings, and the total.
  For the total CPU time per iteration, we also report the 25th and
  75th percentiles across runs (IQR).
  The rightmost column is the speedup with respect to \texttt{1-GREEDY}.
  $\hat\alpha$ is the empirically estimated $\alpha$ of Section~\ref{subsection:runtime_analysis}.}
  \centering

  \small
  \renewcommand{\arraystretch}{0.75}
  \setlength{\tabcolsep}{5pt}

  \begin{tabular}{ccccccc}
    \toprule
    & & \multicolumn{3}{c}{Median Iteration CPU Time (minutes)} & & \\
    \cmidrule(lr){3-5}
    Dataset & Algorithm & IF Computation & Model Refittings & Total
      & Total IQR & Speedup \\
    \midrule

    \multirow{4}{*}{\makecell[c]{
      MNIST-5K \\
       }}
    & \texttt{1-GREEDY}    & --   & 442.30 & 442.30 & [441.94, 443.07] & 1 \\
    & \texttt{GIFS(20,1)}  & 0.51 & 1.21   & 1.72   & [1.58, 1.86] & 257.15 \\
    & \texttt{GIFS(40,1)}  & 0.51 & 2.55   & 3.06   & [2.91, 3.17] & 144.54 \\
    & \texttt{GIFS(100,1)} & 0.51 & 6.10    & 6.61   & [6.53, 6.65] & 60.24 \\
    \midrule

    \multirow{4}{*}{\makecell[c]{
      Waveform \\
      }}
    & \texttt{1-GREEDY}    & --   & 14.48 & 14.48 & [14.03, 14.90] & 1 \\
    & \texttt{GIFS(20,1)}  & 0.01 & 0.31  & 0.32  & [0.14, 0.51] & 45.25 \\
    & \texttt{GIFS(40,1)}  & 0.01 & 0.66  & 0.67  & [0.53, 0.72] & 21.61 \\
    & \texttt{GIFS(100,1)} & 0.01 & 1.50   & 1.51  & [1.47, 1.59] & 9.05 \\
    \bottomrule
  \end{tabular}
  \label{table:gifs_vs_greedy_runtime}
\end{table*}

In the experiments, all model retrainings use warm starts
from the current estimate $\widehat\btheta_{-S}$.
This allows major computational gains compared to full retraining from scratch. 
An empirical verification that this 
approach does not materially affect the removal effect appears in Appendix \ref{appendix:warm_start_verification}.

We use two evaluation metrics. 
The \emph{winning rate} is the fraction of realizations for which a method achieves a better solution with a higher objective \eqref{eq:MISS} compared to that of \GG. 
The \emph{misclassification fraction} (MSF) measures success in this counterfactual evaluation: it is the fraction of realizations in which, after removing the $k$ selected samples, the retrained model misclassifies the test sample.
Higher values indicate better solvers of the $k$-MISS problem.  

Figure~\ref{figure:gifs_vs_greedy_real_datasets} illustrates our results.
A notable general finding is that removing only about $1\%$ of the training samples suffices to change the predicted label of the test sample for roughly $90\%$ of runs on the MNIST-5K and $40\%$ of runs on the Waveform datasets, for both \GIFS and \GG.
Turning to the comparison between methods,
as seen in the various plots, the fast 
\GAMIP yields solutions substantially inferior to \eqref{eq:MISS} compared to \GIFS and \GG. 
Second, \GIFS with a too small pool size (say $m=20$) is also inferior to \GG. 
In contrast, with a larger pool size $m=100$
\GIFS is comparable to \GG.
This is in line with the theoretical findings in Section \ref{section:theoretical}.
Interestingly, with an intermediate value $m=40$, even though \GIFS tests for removal relatively few samples at each iteration it yields slightly better solutions than \GG, particularly on MNIST-5K. This non-monotonic dependence on $m$ is also observed in other experiments, see Appendix
\ref{appendix:additional_experimental_results}.
We discuss a possible explanation for this phenomena in Section~\ref{section:discussion}.
In Appendix~\ref{subsection:realization_level_comparison}, we compare \GIFS with $m=40$ and \GG on each realization separately, and a paired test confirms that the advantage of \GIFS is statistically significant.

Table \ref{table:gifs_vs_greedy_runtime} reports the per-iteration runtime. For both datasets, \texttt{GIFS} achieves substantial speedups over \texttt{1-GREEDY}, often by one to two orders of magnitude. This is in agreement with the complexity analysis in Section \ref{subsection:runtime_analysis}. 
For more results, including cases where $c>1$ improves \texttt{GIFS} 's runtime, see Appendix~\ref{subsection:joint_removal}.

{
\subsection{Data-Driven Rule to Determine $m$} 

We evaluated the two rules described in Section~\ref{section:adaptive_rule}, uniform
sampling (US) and the largest-IF rule (LIF), on the %
MNIST-5K and Waveform datasets.
We fixed $\delta= 200/n$ for both datasets.
Each rule returns a pool size $m$, which we then use to run \texttt{GIFS}
with $c=1$.

Table~\ref{table:choosing_m_experiment_results} presents the selected values of $m$ of both methods, the resulting speedups and resulting average misclassification rates on the given test sample. As expected, uniform sampling chose a smaller value of $m$. 
As accuracy is not monotone in $m$, %
the smaller pool yields slightly better solutions to \eqref{eq:MISS} and  larger speedups.
\begin{table}[t]
\caption{
Performance of \texttt{GIFS} using the pool  \(m\) selected by each rule. \texttt{1-GREEDY} attained a misclassification fraction (MSF) \(0.854\) on MNIST and \(0.334\) on Waveform.
}
\label{table:choosing_m_experiment_results}
\centering
\small
\setlength{\tabcolsep}{5pt}
\begin{tabular}{llccr}
\hline
\textbf{Dataset} & \textbf{Method} & ${m}$ & \textbf{MSF} & \textbf{Speedup}\\
\hline
MNIST    & US    & 61  & 0.871 & 102.03 \\
MNIST    & LIF & 72  & 0.864 & 86.72 \\
\hline
Waveform & US    & 87  & 0.338 & 10.89 \\
Waveform & LIF & 104 & 0.336 & 9.58 \\
\hline
\end{tabular}
\end{table}

}

\section{Discussion}\label{section:discussion}
In this work, we proposed \texttt{GIFS}, a fast algorithm for the $k$-MISS problem.
Our formulation assumes exact IF computations and refitting models till convergence, but neither is essential to the proposed scheme.
From a broader perspective, 
\GIFS can be viewed as a two-stage procedure with cheap global screening followed by accurate local evaluation. 
Screening can use scalable approximations to inverse-Hessian--vector products (iHVPs) \citep{wang2025better}.
Since screening requires only ranking candidates rather than accurately estimating their removal effects, even coarse iHVP approximations may suffice.
Also, instead of exact refitting, one can use an accurate surrogate, such as a Newton-step. 
We discuss these in
Appendix~\ref{appendix:reducing_cost}.
In practice, \GIFS with a moderate pool size can also serve as a proxy for \GG when evaluating other $k$-MISS methods on datasets where running \GG is too slow.
}

{
Next, a possible explanation for the non-monotonic performance of \GIFS as a function of $m$ is noise introduced by model refitting.
For non-convex models, removal effects are evaluated through numerical retraining, so \GG selects the maximum among many potentially noisy evaluations.
Restricting evaluation to a smaller pool may reduce this selection noise, but at the cost of possibly screening out influential samples.
An intermediate $m$ may therefore balance these two effects.
Consistent with this interpretation, we do not observe the same pattern in our OLS and logistic-regression experiments, where small pools already recover the \GG removal sets.
A formal analysis of this trade-off is left for future work. 
}

In addition to noise from model refitting, \texttt{GIFS} relies on IF scores for screening. These scores can be inaccurate, including underestimating removal effects
\citep{hammoudeh2022identifying,what_influence_functions_do_2023,rubinstein2025rescaled}.
Analyzing \texttt{GIFS} with 
more accurate screening rules
is a natural next step.
On the theoretical front, our analysis 
relies on regularity and stability conditions ensuring uniform control of the IF approximation error along the removal path.
Extending \texttt{GIFS} and its guarantees to weaker conditions, including losses that are non-smooth in the model parameters, is an important direction for future work.

\bibliographystyle{apalike}
\bibliography{references}
\clearpage
\appendix
\thispagestyle{empty}

\onecolumn
\aistatstitle{
Supplementary Materials: A Fast Algorithm for the Most Influential Subset Selection Problem
}

\section{Proofs and theoretical analysis}\label{appendix:proofs}
This appendix provides the formal proofs for the theoretical results in Section~\ref{section:theoretical}, as well as an asymptotic analysis of Theorem~\ref{thm:remainder_bound} in the OLS setting. 

\subsection{Proof of Lemma \ref{lem:screening}}\label{app:proof_screening}
\begin{proof}
    
By the definition of the most influential sample is $i^*$,
$
\Delta_{i^*} \ge \Delta_i,\quad \forall i\in[n].
$
Combining this inequality with the definition of the approximation error in \eqref{eq:error} gives
\[
\Delta_{i^*} = \psi_{i^*} + \err_{i^*} \ge \psi_i + \err_i = \Delta_i,
\]
and thus:
\[
\psi_{i^*} \ge \psi_i + \err_i - \err_{i^*}.
\]
Let $j_1$ be the index corresponding to the maximum approximate score,
such that $\psi_{j_1} = \psi_{(1)}$. 
Evaluating the inequality at $i = j_1$ yields
\[
\psi_{i^*} \ge \psi_{(1)} + \err_{j_1} - \err_{i^*}.
\]
To guarantee that the target index 
belongs to the set of top-$m$ influence scores
(i.e., $\psi_{i^*} \ge \psi_{(m)}$), 
it is sufficient that
\[
\psi_{(1)} + \err_{j_1} - \err_{i^*} > \psi_{(m)}.
\]
Rearranging the terms gives,
\[
\psi_{(1)} - \psi_{(m)} > \err_{i^*} - \err_{j_1}.
\]
By the triangle inequality, 
the right-hand side can be upper bounded by the follows,
\[
\err_{i^*} - \err_{j_1} \le |\err_{i^*}| + |\err_{j_1}| \le 2 \max_{i \in [n]} |\err_i|.
\]
Thus, the condition stated in the lemma is sufficient.
\end{proof}

\subsection{Proof of Theorem~\ref{thm:remainder_bound}}
\label{app:proof_remainder_bound}
The proof follows that of Theorem 1 in \citet{giordano2019swiss}, but bounds the error at each estimator along the sequence of removals.
For $S\subset[n]$, let $H_{-S}(\btheta) = \sum_{i \notin S} H_i(\btheta)+n\lambda I = H(\btheta)-\sum_{i\in S}H_i(\btheta)$ be the Hessian after removing $S$. Note that sample removals do not affect the regularization term.
Before proving the theorem, we present the following auxiliary lemmas.

\begin{proposition}[Proposition 2 in \citep{giordano2019swiss}]
    \label{prop2}
Let $A$ and $B$ be two square matrices. 
Assume that $\|A^{-1}\|_{{}} \le C_{{}}$ for some finite $C_{{}}$. 
For any $B$ such that
$\|A - B\|_{{}} \le \frac{1}{2} C_{{}}^{-1}$, it holds that $\|B^{-1}\|_{{}} \le 2C_{{}}$.
\end{proposition}
We use the following notation for the $\eps$-ball around the full-sample minimizer $\wbt$ in \eqref{eq:theta_ERM}:
\begin{definition}
For any $\eps > 0$, we denote by $B_\eps$ the $\eps$-ball around $\wbt$. That is,
\[
\mathcal{B}_\eps = \{\btheta \in \Theta : \|\btheta - \wbt\|_2 \le \eps\}.
\]
\end{definition}
Throughout the following lemmas, let $S \subset [n]$ be an arbitrary subset of removed samples of size $|S| = s \leq k$, and define
 $r_s \coloneqq s \delta_g C_{\mathrm{op}}$. In the proof of Theorem~\ref{thm:remainder_bound}, we apply the lemmas with $s=t$ and with $s=t+1$.
\begin{lemma}[Lemma 2 in \citep{giordano2019swiss}]
    \label{lemma:small_param_change}
    Under Assumptions  \ref{as:smooth_loss}, \ref{as:H_inv} and \ref{as:ub_grad_H}, it follows that $\wbt_{-S}\in \mathcal{B}_{r_s}$.
\end{lemma}
The proof is as in \citet{giordano2019swiss}, with their Condition 1 replaced by Assumption~\ref{as:ub_grad_H}.
We denote $H \coloneqq H(\wbt)$.
The next lemma states a bound for the quantity $\|H_{-S}(\btheta) - H\|_{{}}$.
This bound is needed since, at iteration $t$, the IF approximation is formed around the current estimator $\wbt^{(t)}$ rather than around $\wbt$.
\begin{lemma}
    \label{lemma:Haessian_diff}
    Under Assumptions \ref{as:smooth_loss}-\ref{as:ub_grad_H},
    if $r_s \leq \rho $, then
    \begin{align}
    \sup_{\btheta \in \mathcal{B}_{r_s}}
     \|H_{-S}(\btheta) - H\|_{{}}
    \leq
     sn(\delta_H +L_H C_{\mathrm{op}}  \delta_g /\sqrt{n}  ).
     \label{eq:H-H_s}
    \end{align}

\end{lemma}
\begin{proof}
    By the triangle inequality,
    for any $\btheta \in \mathcal{B}_{r_s}$,
\begin{align}
    \|H_{-S}(\btheta) - H\|_{{}} = \Big\|H(\btheta) - H - \sum_{i\in S} H_i(\btheta)\Big\|_{{}} \leq \|H(\btheta) - H\|_{{}} + \sum_{i\in S} \|H_i(\btheta)\|_{{}}.
\end{align}
Since $r_s  \leq \rho $,
then $\btheta \in \mathcal{B}_{r_s} \subset \mathcal{B}_{\rho}$,
and thus we can apply Assumption \ref{as:H_lipschitz} to bound the first term, in which the regularization term cancels:
\[
\|H(\btheta) - H\|_{{}} \leq L_H \sqrt{n} \|\btheta - \wbt\|_2
\leq r_s L_H  \sqrt{n}.
\]
For the second term, by Assumption \ref{as:ub_grad_H},
\[
\sum_{i\in S} \|H_i(\btheta)\|_{{}} \leq s \delta_H n.
\]
Combining the two bounds yields \eqref{eq:H-H_s}.
\end{proof}    
The following lemma is similar to Lemma 5 in \citet{giordano2019swiss}, 
but we present a slightly weaker version that is sufficient for our purposes.
\begin{lemma}
    \label{lemma:ub_H_inv}
    Under Assumptions \ref{as:smooth_loss}-\ref{as:ub_grad_H}, 
    if
    $r_s\leq \rho$
    and
    $
    2s (\delta_H +\delta_g L_H C_{\mathrm{op}}/\sqrt{n})\leq C_{\mathrm{op}}^{-1},
    $
    then
    \[
    \sup_{\btheta \in \mathcal{B}_{r_s}} \|H_{-S}^{-1}(\btheta)\|_{{}} \leq 2C_{\mathrm{op}}/n.
    \]
\end{lemma}
\begin{proof}
By Assumption~\ref{as:H_inv}, $\|H^{-1}\|\leq C_{\mathrm{op}}/n$.
By Lemma~\ref{lemma:Haessian_diff} and the second condition of the lemma, for every $\btheta\in\mathcal{B}_{r_s}$,
\[
\|H_{-S}(\btheta)-H\|\leq sn\left(\delta_H+\delta_g L_H C_{\mathrm{op}}/\sqrt{n}\right)\leq \frac{n}{2C_{\mathrm{op}}}.
\]
Applying Proposition~\ref{prop2} with $A=H$, $B=H_{-S}(\btheta)$ and $C=C_{\mathrm{op}}/n$ gives the result.
\end{proof}
The same arguments show that the bounds of Lemmas~\ref{lemma:Haessian_diff} and~\ref{lemma:ub_H_inv} also hold for the average $\int_0^1 H_{-S}(\btheta_u)\,du$ along any path $\{\btheta_u\}_{u\in[0,1]}\subset\mathcal{B}_{r_s}$.

Before we prove Theorem~\ref{thm:remainder_bound}, we introduce the following notation.
For any iteration $t = 0, \ldots, k-1$ of the \texttt{GIFS} algorithm, 
we denote by $S^{(t)}$ the set of removed samples at step $t$. 
We denote by $\wbt^{(t)}$ the exact ERM computed on the training set $S^{(t)}$ removed.
For any $i \in [n]\setminus S^{(t)}$,  the exact ERM  with 
$S^{(t)} \cup \{i\}$ removed is denoted by $\wbt^{(t)}_{-i}$.
Finally, we write $\bg_i^{(t)}=\bg_i(\wbt^{(t)})$ and 
$H^{(t)} = H_{-S^{(t)}}(\wbt^{(t)}) = \sum_{i \notin S^{(t)}} H_i(\wbt^{(t)})+n\lambda I$.

\begin{proof}[Proof of Theorem~\ref{thm:remainder_bound}]

By definition, the 
difference between the exact
effect of removing sample $i\in [n]\setminus S^{(t)}$ and its IF score is
\[
\err_i^{(t)} = \Delta_i^{(t)} - \psi_i^{(t)} = 
    \hat{\phi}\big(\wbt^{(t)}\big) - \hat{\phi}\big(\wbt_{-i}^{(t)}\big) -\psi_i^{(t)}.
\]
By the  mean value theorem, there exists an intermediate point $\tilde{\btheta}^{(t)}$
on the line between $\wbt^{(t)}$ and $\wbt_{-i}^{(t)}$ such that:
\[
\err_i^{(t)} = \left( \nabla_{\btheta} \phi\big(\tilde{\btheta}^{(t)}\big)\right)^\top\left( \wbt^{(t)} - \wbt_{-i}^{(t)}\right) - \psi_i^{(t)}.
\]
Inserting the definition of the approximate score $\psi_i^{(t)} = - \nabla_{\btheta} \phi\big(\wbt^{(t)}\big)^\top (H^{(t)})^{-1} \bg_i^{(t)}$ 
into the above equation gives
\[
\err_i^{(t)} = \left( \nabla_{\btheta} \phi\big(\tilde{\btheta}^{(t)}\big)\right)^\top\left( \wbt^{(t)} - \wbt_{-i}^{(t)}\right) + \nabla_{\btheta} \phi\big(\wbt^{(t)}\big)^\top (H^{(t)})^{-1} \bg_i^{(t)},
\]
or equivalently,
\[
\err_i^{(t)} = \left( \nabla_{\btheta} \phi\big(\tilde{\btheta}^{(t)}\big) - \nabla_{\btheta} \phi\big(\wbt^{(t)}\big)\right)^\top
\left( \wbt^{(t)} - \wbt_{-i}^{(t)}\right)
 + \nabla_{\btheta} \phi\big(\wbt^{(t)}\big)^\top \left((H^{(t)})^{-1} \bg_i^{(t)} + \wbt^{(t)} - \wbt_{-i}^{(t)}\right),
\]
By Cauchy-Schwarz and the triangle inequality,
\begin{align}
\left|\err_i^{(t)}\right| &\leq \left\|\nabla_{\btheta} \phi\big(\tilde{\btheta}^{(t)}\big) - \nabla_{\btheta} \phi\big(\wbt^{(t)}\big)\right\|_2 \left\|\wbt^{(t)} - \wbt_{-i}^{(t)}\right\|_2 + \left\|\nabla_{\btheta} \phi\big(\wbt^{(t)}\big)\right\|_2 \left\|(H^{(t)})^{-1} \bg_i^{(t)} + \wbt^{(t)} - \wbt_{-i}^{(t)}\right\|_2. \nonumber
\end{align}
By Assumption \ref{as:smooth_tf}, $\nabla_\theta \phi$ is $L_\phi$-Lipschitz and  bounded by $B_\phi$ in $\Theta$. Thus,
\begin{align}
|\err_i^{(t)}| &\leq L_\phi \|\tilde{\btheta}^{(t)} - \wbt^{(t)}\|_2 \|\wbt^{(t)} - \wbt_{-i}^{(t)}\|_2 + B_\phi \|(H^{(t)})^{-1} \bg_i^{(t)} + \wbt^{(t)} - \wbt_{-i}^{(t)}\|_2. \nonumber
\end{align}
Since $\tilde{\btheta}^{(t)}$ is on the line between $\wbt^{(t)}$ and $\wbt_{-i}^{(t)}$, 
then $\|\tilde{\btheta}^{(t)} - \wbt^{(t)}\|_2 \leq \|\wbt^{(t)} - \wbt_{-i}^{(t)}\|_2$.
Hence,
\begin{align}
    \label{eq:ub_tau}
|\err_i^{(t)}| &\leq L_\phi \|\wbt^{(t)} - \wbt_{-i}^{(t)}\|^2_2 + B_\phi \|(H^{(t)})^{-1} \bg_i^{(t)} + \wbt^{(t)} - \wbt_{-i}^{(t)}\|_2. 
\end{align}
Note that the above bound is combination of two terms.
The first term is the (squared) $\ell_2$-distance between the leave-one-out parameter $\wbt^{(t)}_{-i}$ 
and $\wbt^{(t)}$.
The second term is the approximation error of the first-order Taylor expansion of $\wbt^{(t)}_{-i}$ 
around $\wbt^{(t)}$.

By Assumptions \ref{as:smooth_loss} and \ref{as:H_inv} (smoothness and non-degeneracy), the minimizer $\wbt^{(t)}_{-i}$ is well-defined and, by the fundamental theorem of calculus,
\[
 \wbt^{(t)}_{-i} = \wbt^{(t)} + (\tilde H_{-i}^{(t)})^{-1} \bg_i^{(t)},
\]
where  $\tilde{H}^{(t)}_{-i} \coloneqq \int_0^1 H_{-\left(S^{(t)}\cup\{i\}\right)}\big(\wbt^{(t)}+u(\wbt^{(t)}_{-i}-\wbt^{(t)})\big)\, du$ is the leave-out Hessian averaged along the segment between $\wbt^{(t)}$ and $\wbt^{(t)}_{-i}$.
See Section A.3 in \citet{giordano2019swiss} for more details about this derivation.
Inserting the above equation into \eqref{eq:ub_tau} gives
\begin{align}
|\err_i^{(t)}| &\leq L_\phi \|(\tilde H_{-i}^{(t)})^{-1} \bg_i^{(t)}\|^2_2 
    + B_\phi \|\left((H^{(t)})^{-1} - (\tilde H_{-i}^{(t)})^{-1}\right) \bg_i^{(t)}\|_2. \nonumber \\
&\leq L_\phi \|(\tilde H_{-i}^{(t)})^{-1}\|^2 \,\|\bg_i^{(t)}\|^2_2
    + B_\phi \left\|(H^{(t)})^{-1} - (\tilde H_{-i}^{(t)})^{-1}\right\|_{{}} \,\|\bg_i^{(t)}\|_2. \nonumber
\end{align}
By the identity of square invertible matrices: $A^{-1} - B^{-1} = A^{-1}(B - A)B^{-1}$, it follows that
\begin{align}
|\err_i^{(t)}| &\leq L_\phi \|(\tilde H_{-i}^{(t)})^{-1}\|^2 \,\|\bg_i^{(t)}\|^2_2
    + B_\phi \|(\tilde H_{-i}^{(t)})^{-1}\|_{{}} \,\|\tilde H_{-i}^{(t)} - H^{(t)}\|_{{}} 
    \,\|(H^{(t)})^{-1}\|_{{}} \,\|\bg_i^{(t)}\|_2.  \nonumber
\end{align}

We are now ready to bound the two terms in the above equation.
By Lemma~\ref{lemma:small_param_change} with $s=t$ and $s=t+1$, both $\wbt^{(t)}$ and $\wbt^{(t)}_{-i}$, and hence the segment between them, lie in $\mathcal{B}_{r_{t+1}}$.
Since $t+1\leq k$, the conditions $\delta_g \leq \rho C_{\mathrm{op}}^{-1}/k$ and
$\delta_H +\delta_g L_H C_{\mathrm{op}}/\sqrt{n} \leq C_{\mathrm{op}}^{-1}/2k$ imply the conditions of Lemmas~\ref{lemma:Haessian_diff} and~\ref{lemma:ub_H_inv} for $s=t+1$, and hence for $s=t$.
Thus, by Lemma~\ref{lemma:ub_H_inv} and the remark following it,
\begin{align}
    \label{eq:H_inv_ub}
\|(\tilde{H}^{(t)}_{-i})^{-1}\|_{{}}, \|(H^{(t)})^{-1}\|_{{}} \leq 2C_{\mathrm{op}}/n.    
\end{align}
By Assumption \ref{as:ub_grad_H}, $\|\bg_i^{(t)}\|_2 \leq n \delta_g$. 
Combining this with the above two equations gives
\begin{align}
    \label{eq:ub_tau_3}
    |\err_i^{(t)}| \leq 4 C_{\mathrm{op}}^2 \delta_g \left(
L_\phi \delta_g + B_\phi    \|\tilde{H}^{(t)}_{-i}-H^{(t)}\|_{{}}/n\right).
\end{align}
Our final step is to bound the perturbation term $\|\tilde{H}^{(t)}_{-i}-H^{(t)}\|_{{}}$. 
By definition
\begin{align}
    \tilde{H}^{(t)}_{-i}-H^{(t)} &= \left(\tilde{H}^{(t)}_{-i} -H\right) + \left( H - H_{-S^{(t)}}(\wbt^{(t)}) \right).\nonumber
\end{align}
Hence, by Lemma \ref{lemma:Haessian_diff} with $s=t+1$ (and the remark following Lemma~\ref{lemma:ub_H_inv}) and with $s=t$,
\begin{align}
    \left\|\tilde{H}^{(t)}_{-i} -H\right\| &\leq n(t+1) \left(\delta_H +\delta_g L_H C_{\mathrm{op}}/\sqrt{n}\right) \nonumber\\
    \left\|H_{-S^{(t)}}(\wbt^{(t)}) - H\right\| &\leq nt \left(\delta_H +  \delta_g L_H C_{\mathrm{op}}/\sqrt{n}\right). \nonumber
\end{align}
Therefore,
\begin{align}
    \label{eq:diff_H_bound}
    \|\tilde{H}^{(t)}_{-i}-H^{(t)}\|_{{}} &\leq 2n(t+1) \left(\delta_H + \delta_g L_H C_{\mathrm{op}}/\sqrt{n}\right)
\end{align}
Combining \eqref{eq:ub_tau_3} and \eqref{eq:diff_H_bound} gives
\begin{align}
|\err_i^{(t)}| &\leq 
4C_{\mathrm{op}}^2 \delta_g \left(L_\phi \delta_g + 2B_\phi (t+1)
\left(\delta_H + \delta_g L_H C_{\mathrm{op}}/\sqrt{n}\right)\right), \nonumber
\end{align}
which completes the proof.
\end{proof}

\subsection{OLS specialization and comparison with prior bounds}
\label{appendix:ols_specialization}
Here, we examine the implications of Theorem~\ref{thm:remainder_bound} in a
simple setting and compare its scaling with prior work. As discussed in the
main text, \citet{giordano2019swiss} bound the error of the linear
approximation $\wbt^{\mathrm{lin}}(\bw)$ to the weighted
estimator $\wbt(\bw)$. A direct comparison is not immediate,
however, because our Assumption~\ref{as:ub_grad_H} differs from their
Condition~1. We therefore compare the asymptotic behavior of the two bounds
in a common linear-regression setting, as also studied in
\citet{rubinstein2025rescaled}.

Consider ordinary least squares with predictor
$f_{\btheta}(\bx)=\bx^\top\btheta$ and a linear target function
$\phi(\btheta)=\bv^\top\btheta,
$ where $\bv\in\mathbb S^{p-1}.$
For example, $\bv=(1,0,\ldots,0)^\top$ gives
$\phi(\btheta)=\theta_1$.
In this setting, the gradient and the Hessian of a sample $i$ are given by $\bg_i(\btheta) = ( \btheta^\top \bx_i-y_i) \bx_i$ and $H_i(\btheta) = \bx_i \bx_i^\top$, respectively.
Assume that $k, p \ll n$ and that the samples $(\bx_i, y_i)$ are independent, zero-mean sub-Gaussian random variables, with $\E[\bx_i\bx_i^\top]\succ 0$ and a possibly misspecified linear model. We set $\lambda=0$.

Assumption~\ref{as:ub_grad_H} bounds the gradients uniformly over $\Theta$, which for OLS is loose: if $\Theta$ has radius $O(1)$, then $\sup_{\btheta\in\Theta}\|\bg_i(\btheta)\|_2 = O(p)$.
However, the proof of Theorem~\ref{thm:remainder_bound} uses this bound only at the estimators $\wbt_{-S}$ with $|S|\leq k$. Hence, $\delta_g$ can be replaced by
$\delta_g' \coloneqq \frac{1}{n}\max_{i\in[n]}\max_{|S|\leq k}\|\bg_i(\wbt_{-S})\|_2$.
Let $r_i = y_i-\bx_i^\top\wbt$ be the OLS residuals. Then,
\[
\|\bg_i(\wbt_{-S})\|_2
\leq \left(\|\bx_i\|_2\,\|\wbt_{-S}-\wbt\|_2 + |r_i|\right)\|\bx_i\|_2 .
\]
With high probability and up to logarithmic factors, $\|\bx_i\|_2 = O(\sqrt p)$ and $|r_i| = O(1)$ for all $i$.
Similarly, $\|\wbt_{-S}-\wbt\|_2 = O\big((k+\sqrt{kp})/n\big)$ for all $|S|\leq k$ \citep[see Theorem~3.2 in][]{azar2025robustness}.
Hence, for $kp\ll n$, $\delta_g' = O(\sqrt p/n)$.

In this setting, the quantities appearing in Theorem~\ref{thm:remainder_bound} are bounded as follows:
\begin{itemize}
    \item  With high probability, the constant in Assumption~\ref{as:H_inv} satisfies $C_{\mathrm{op}} = O(1)$.
    \item The Hessian matrix $H(\btheta) = \sum_{i\in [n]}\bx_i\bx_i^\top$ is independent of $\btheta$, which yields
    $L_H = 0$.
    \item The bound on the individual gradients at the visited estimators is $\delta_g' = O(\sqrt{p}/n)$, as shown above.
    \item The uniform bound on the individual  Hessians, up to logarithmic factors, is  $\delta_H = O(p/n)$,  with high probability.

    \item The Lipschitz constants of $\phi$ are $B_\phi = 1$ and $L_\phi = 0$.
\end{itemize}
Then, for $k\ll n/p$, Theorem \ref{thm:remainder_bound} implies that for each iteration $t$ of \texttt{GIFS},
\begin{align}
\max_{i \in [n]} |\err_i^{(t)}| \leq O\left(\frac{(t+1)p^{3/2}}{n^2}\right). \nonumber
\end{align}

This bound is not directly comparable to that of \citet{giordano2019swiss}, who bound the error of the linear approximation around the full-sample estimator $\wbt$, whereas we bound the leave-one-out error around the current estimator $\wbt^{(t)}$.
The two quantities coincide at $t=0$, where our bound is $O(p^{3/2}/n^2)$, while Theorem 1 of \citet{giordano2019swiss} gives $O(p^4/n^2)$ and requires $k \ll n/p^2$ \citep[Appendix B.2]{rubinstein2025rescaled}.
The improved dependence on $p$ follows from bounding individual gradients and Hessians in the Euclidean and operator norms, rather than weighted sums in entry-wise $L_1$ norms; see also \citet{rubinstein2026accuracy}, who note that existing bounds scale poorly with the dimension.
Finally, our bound grows linearly rather than quadratically with $t$, since \GIFS refits the model exactly at each iteration, so approximation errors do not accumulate.

{
\section{Related Work}
\label{appendix:miss_methods}

This appendix complements the brief treatment in Section~\ref{sec:miss} by providing additional background on influence-based approximations for the $k$-MISS problem \eqref{eq:MISS}, as well as on unrolling-based methods, which we compare against in Appendix~\ref{subsection:comparison_to_unrolling}.
In Appendix~\ref{subsection:related_problems}, we discuss related problems.
Throughout this appendix, we use the following notation, 
which generalizes the one introduced in Section~\ref{sec:miss}.
Given a training set $\{\bz_i=(\bx_i,y_i)\}_{i\in[n]}$ and a weight vector
$\bw\in[0,1]^n$, let  
$L_n(\btheta;\bw)=\sum_{i=1}^n w_i\,\ell(\bz_i;\btheta)$
be the weighted empirical loss.
We denote the weighted-ERM estimator as
$\wbt(\bw)$,
given by
\begin{equation}
\label{eq:weighted_erm}
\wbt(\bw) \coloneqq
\argmin_{\btheta\in\Theta}\left\{L_n(\btheta;\bw)+\frac{n\lambda}{2}\|\btheta\|_2^2\right\}.
\end{equation}
The full-sample ERM is $\wbt=\wbt(\mathbf{1}_n)$, where $\mathbf{1}_n\in\R^n$ is the all-ones vector. For a subset $S\subseteq[n]$ the leave-$S$-out estimator is
$\wbt_{-S}=\wbt(\bw^{(S)})$, where
$w^{(S)}_i=\ind(i\notin S)$, 
and $\ind(\cdot)$ denotes the indicator function.

\subsection{Influence-Based Approximations}
\label{appendix:if_based_methods}

This subsection expands on Section~\ref{subsection:influence_based_approximations}.
For completeness, we first present the derivation of the influence scores $\psi_i$, then discuss the
additivity assumption underlying \AMIP and other variants of IF-based methods.

\paragraph{Derivation of the influence scores.}
Let $H = \nabla^2 L_n(\wbt)+n\lambda I$ denote the full-sample empirical
Hessian, assumed to be invertible.
For any weight vector $\bw$, the weighted-ERM estimator
$\wbt(\bw)$ of \eqref{eq:weighted_erm} is approximated by a
first-order Taylor expansion around $\bw=\mathbf{1}_n$,
\begin{equation}
\label{eq:lin_approx}
    \wbt^{\text{lin}}(\bw) = \wbt
    + \sum_{i=1}^n (w_i - 1)\,\mathcal{I}_i,
\end{equation}
where
$\mathcal{I}_i = -H^{-1}\nabla_\theta \ell(\bz_i;\wbt) \in \R^p$
is the influence function of the $i$-th sample on the parameters.
For a continuously differentiable TF $\phi$, applying the chain rule to
\eqref{eq:lin_approx} gives 
\[
    \label{eq:linear_approximated_change}
    \phi^{\text{lin}}(\bw) = \phi(\wbt) + \sum_{i=1}^n (w_i - 1)\psi_i,
\]
where the individual IF-scores are
$\psi_i = \nabla_\theta\phi(\wbt)^\top \mathcal{I}_i$ as in
\eqref{eq:inf_score}.
Setting $\bw = \bw^{(\{i\})}$, so that only the $i$-th weight is zeroed,
recovers the single-sample case
$\phi(\wbt)-\phi(\wbt_{-i}) \approx \psi_i$.
Since all $n$ scores share the factor
$\nabla_\theta\phi(\wbt)^\top H^{-1}$, they are obtained from a
single trained model with no refitting, which is what makes influence-based
methods attractive for $k$-MISS.
See \citet{hampel2005robust} for a full derivation of influence functions.

\paragraph{On the additivity assumption.}
\AMIP \citep{broderick2026_amip_part1} evaluates a subset $S$ by
$\sum_{i\in S}\psi_i$, which requires no refitting at all and reduces
\eqref{eq:MISS} to influence functions calculations followed by sorting.
Two distinct errors enter this solution.
The first is the approximation error of the individual IF scores. Since $\psi_i$ is
only a first-order proxy for the exact removal effect $\phi(\wbt)- \phi(\wbt_{-i})$, it may approximate this change poorly, especially in non-convex models such as neural networks\citep{basu2020influence}.
The second is specific to additivity. 
Even assuming exact individual effects, their
sum need not equal the joint effect of removing $S$ \citep{guu2023simfluence}.
Such deviations are not confined to complex models.
\citet{huang2025approximations} and \citet{miss_challenges_2024} construct
failure cases for additive schemes in low-dimensional OLS, where the exact
leave-$S$-out effect is available in closed form.
The phenomenon is also not new: masking among several influential observations
was studied in the regression-diagnostics literature
\citep{gray_1984,pena_1995}.

\paragraph{\GAMIP.}
Proposed by \citep{huang2025approximations}, the method removes one sample per
iteration and recomputes all remaining scores after each removal.
It therefore never sums scores across samples, so the additivity error above
does not arise, while the approximation error $\err_i$ of the individual scores
does.
In the notation of Section~\ref{section:gifs}, it is the special
case $\texttt{GIFS}(m{=}1,c{=}1)$: a candidate pool of size one, evaluated
exactly.
Its accuracy therefore rests on the single top-ranked score being the right
one at every iteration, which is precisely the requirement that a larger pool
relaxes.

\paragraph{More Accurate IF variants.}
\citet{basu2020second} derive a second-order expansion that captures
interactions within the removed group.
\citet{rubinstein2025rescaled} propose rescaled influence functions, which
correct the systematic tendency of first-order scores to underestimate the
magnitude of removal effects.

\subsection{Unrolling-Based Approximations}
\label{subsection:unrolling_based_approximations}

A second family estimates the effect of a training sample by differentiating
through the optimization trajectory rather than only through the final ERM
solution.
This distinction matters for non-convex models, or for models that have not
converged to a stationary point.
Whereas influence functions describe the local sensitivity of an optimum to
changes in data weights, unrolling methods track how such a perturbation
propagates through the sequence of optimization updates, and can therefore
account for properties of the training procedure itself, including early
stopping, learning-rate schedules, and the order in which samples are
encountered.

An early example is \texttt{SGD-Influence} \citep{hara2019data-cleansing},
which measures influence through an SGD trajectory in which the sample of
interest is omitted, retracing the updates and using intermediate models to
approximate the resulting parameter change.
Propagating a perturbation through the trajectory, however, incurs substantial
computational and storage costs.
A related approach is \texttt{HyDRA} \citep{chen2021hydra}, which computes
hypergradients of the target function with respect to sample weights by
unrolling the optimization steps, and introduces a Hessian-free approximation
to reduce the cost.

More recently, \citet{bae2024training} proposed \texttt{SOURCE}, an approximate
unrolling method that retains the advantages of trajectory-based attribution
without storing the complete trajectory.
\texttt{SOURCE} divides training into several segments, estimates an average
gradient and Hessian within each from saved checkpoints, and uses these to
approximate how a perturbation propagates.
It therefore remains informative when the final model is not close to a
stationary point, and \citet{bae2024training} report that it identifies more
influential subsets than other unrolling methods, particularly in the
non-stationary regime.

\subsection{Related Problems}
\label{subsection:related_problems}
The literature on data attribution is vast, and a full review is beyond the scope of this paper; see \citet{hammoudeh2024training} for a survey.
Here, we focus on three related problems that, like $k$-MISS, select training samples by their effect on the model, but with different goals.

\paragraph{Robustness auditing.}
Robustness auditing asks whether a conclusion drawn from a trained model, such as the sign of a regression coefficient, can be overturned by removing a small fraction of the training data \citep{broderick2026_amip_part1}.
Several works compute certified lower bounds on the number of samples that must be removed to overturn such a conclusion, mainly for linear regression \citep{moitra2022provably,rubinstein2025robustness}.
From a statistical perspective, \citet{azar2025robustness} show that with i.i.d.\ sub-Gaussian data, OLS is robust to the removal of any $k\ll\sqrt{np}/\log n$ samples, and attribute the sensitivity reported in applied studies to heavy-tailed responses or correlated samples.
$k$-MISS solvers such as \GIFS are complementary: they output an explicit removal set, and hence an upper bound on the number of samples that must be removed.
Together with certified lower bounds, they bracket this number.

\paragraph{Identifying mislabeled and detrimental samples.}
Influence functions and related gradient-based scores are also used to identify mislabeled or otherwise detrimental training samples, whose removal \citep{koh2017understanding,chhabra2025outlier} or relabeling \citep{kong2021resolving} improves the model.
In $k$-MISS terms, the target function is a loss, for example on a validation set, which the removal should decrease.
These methods typically score all samples once at the full-sample model and remove the top-scored ones, as in \AMIP.

\paragraph{Coreset selection and data pruning.}
These methods select a subset of the training set such that training on it preserves the overall performance \citep{maharana2024d2}, or improves the performance on a target task \citep{less_2024}; see \citet{moser2025coreset} for a recent survey.
In contrast to $k$-MISS, which removes a few samples to change a target function as much as possible, these methods typically remove a large fraction of the training set.
Nonetheless, both problems rely on per-sample scores, such as difficulty scores \citep{maharana2024d2} or gradient-based influence estimates \citep{less_2024}.

\section{\GIFS Performance Across Models and Datasets}\label{appendix:additional_experimental_results}
In this section, we present additional empirical observations that provide a better insight on \GIFS. 
Throughout this paper, we consider five datasets:
\begin{itemize}[leftmargin=10pt]

    \item {\textbf{Year Prediction} \citep{year_prediction_msd_203}: a dataset of 90 audio features of mostly western and commercial tracks, ranging from 1922 to 2011. The goal is to predict the release year of a song. The dataset contains 463715 training instances and 51630 test instances. The dataset is licensed under the CC-BY 4.0 license.}

    \item {\textbf{Adult} \citep{adult_2}: a tabular dataset of census data 
    for 48842 individuals, each with 14 features and 
    their annual income. 
    The goal is to predict whether the annual income of an individual exceeds \$50K/yr. 
    In our experiments, we 
    randomly sampled 50 of them as the test set (leaving 48792 as the training set). The dataset is licensed under the CC-BY 4.0 license.}
    
    \item \textbf{MNIST} \citep{mnist_1998}: a dataset of hand written digits (0-9) images. Each image is represented as a $28\times28$ gray-scale image. The dataset contains 60000 training samples and 10000 test samples. The dataset is licensed under the CC-BY-SA 3.0 license. 

    \item {\textbf{Fashion-MNIST} \citep{Xiao2017FashionMNISTAN}: a dataset comprising of $28\times28$ grayscale images of 70,000 fashion products from 10 categories, with 7,000 images per category. The training set has 60,000 images and the test set has 10,000 images. The dataset is licensed under the CC-BY 4.0 license.}

    \item \textbf{Waveform} \citep{waveform_1984}: a dataset of synthetic waveform data, classified into 3 classes of waves and characterized by 21 features. The dataset contains 5000 samples, and we sampled 60 of them as the test set (leaving 4940 for training purposes). The dataset is licensed under the CC-BY 4.0 license.
\end{itemize}

\subsection{{Comparison with Approximate Unrolling}}
\label{subsection:comparison_to_unrolling}

{
In this section, we compare \texttt{GIFS} to \texttt{SOURCE}, an approximate unrolling method (see Section~\ref{subsection:unrolling_based_approximations} ) that approximates the $k$-MISS problem. To this end, we repeat the following experiment by \citet{bae2024training} on the Fashion-MNIST dataset. 
Following \citet{bae2024training}, we randomly sample 6000 instances, uniformly distributed across the target classes.
For each correctly classified test example, each method removes $k$ samples and retrains the model on the remaining training set. 
We evaluate two training regimes. 
In the {\em converged} regime, the model is optimized until the training loss stabilizes. 
In the {\em non-converged} regime, training is stopped after 20 epochs. 
We use warm-start initialization in the {\em converged} regime to keep our experiments consistent.
}
\begin{figure}[t]
  \begin{center}
    \includegraphics{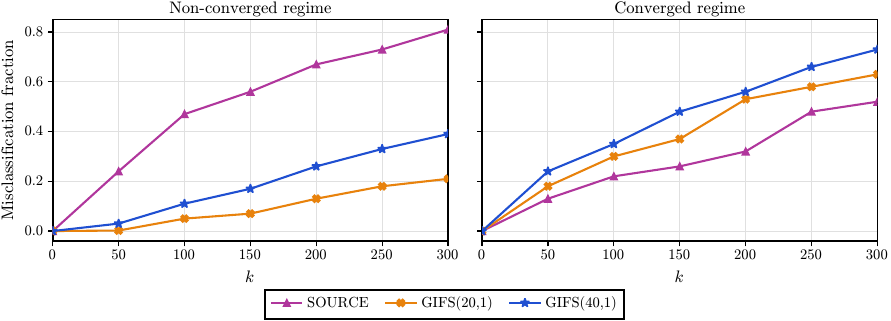}
  \end{center}
  \caption{
  Subset-removal counterfactual evaluation comparing \texttt{GIFS} and \texttt{SOURCE}. \textbf{Left}: non-converged training regime where retrainings are initialized with random weights.  \textbf{Right}: converged training regime where  retrainings are initialized based on the latest optimal estimator found.
 }
\label{figure:gifs_vs_source_fmnist}
\end{figure}

Figure \ref{figure:gifs_vs_source_fmnist} shows  the fraction of test instances whose prediction changes after removing $k$ samples.
In the {\em converged} regime, \texttt{GIFS} is consistently more effective than \texttt{SOURCE}.
In contrast, in the {\em non-converged} regime, \texttt{SOURCE} performs better. 
This behavior is consistent with the design of \texttt{SOURCE}, which is intended to capture trajectory-dependent effects that are particularly important when training is stopped before convergence.

\subsection{Comparison with Fractional MISS Selection}
\label{subsection:exact_solver_comparison}
Here, we compare \GIFS with the exact solution of the \(k\)-MISS problem in the partial linear model setting of \citet{konrad2026testing}. We use their Mongolia microcredit dataset ($n=961$) and take the target function \(\phi\) to be the treatment coefficient. Following their setup, we center the treatment and outcome on the full sample and keep these values fixed throughout the removal procedure. We consider several removal budgets $k$, ranging up to $30\%$ of the training set, and multiple pool sizes $m$ with \(c=1\). For every set of parameters, \GIFS selects the same removal set as the exact solver. This holds even for \(m=1\), for which \GIFS reduces to \GAMIP.

\subsection{Results for Additional Datasets}
\label{subsection:additional_datasets}
This section complements Section~\ref{section:experiments} by extending the comparison to additional datasets and by examining \GIFS on larger datasets and different model classes.

Influenced by \citet{miss_challenges_2024}, for the rest of Section~\ref{appendix:additional_experimental_results},
the quality of a candidate removal set $S$ of size $k$ is measured by the 
Relative-Removed-Effect (RRE), defined as
\begin{equation}
\text{RRE} 
= 
\frac{\text{k-sample removal effect}}{\left|\text{original TF}\right|}
=
\frac{\phi(\widehat\btheta)-\phi(\widehat\btheta_{-S})}{\big|\phi(\widehat\btheta)\big|}.
\label{eq:RMS_def}
\end{equation}
The higher is the RRE of a set $S$ computed by an algorithm, the better.

First, we compare \GIFS to \GAMIP and \GG on the Year Prediction and Adult datasets.
For Year Prediction, we fit OLS. For all $m\geq 2$, \GIFS removes exactly the same subset as \GG.
Similarly, for Adult, using logistic regression, all \GIFS variants with candidate pool size $m\geq 7$ recover exactly the same removal set as \GG.
For both datasets, \GAMIP performs somewhat worse. The median speedup of \GIFS with $m=10$ compared to \GG for the Adult dataset is $663.01$. A similar comparison for Year Prediction is less insightful since exact removal effects for OLS are available in closed form.

\begin{figure}
  \begin{center}
    \includegraphics{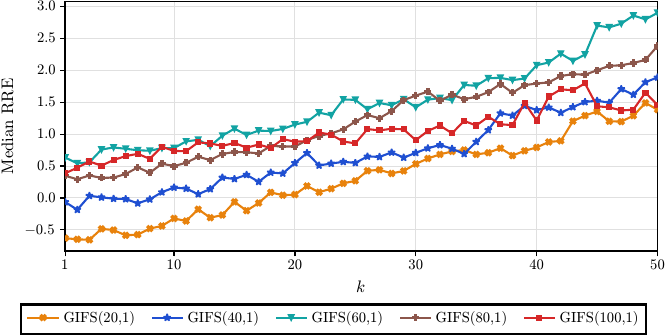}
  \end{center}
  \caption{{Accuracy of different \texttt{GIFS} variants, 
  presented as the median RRE over 50 test samples for the FMNIST dataset trained on a simple CNN.}}
\label{figure:cnn_figure}
\end{figure}

Next, we analyze \GIFS on Fashion-MNIST.
We use the CNN architecture described in Appendix~\ref{appendix:experiments_details}.
We omit \GG because of its prohibitive computational cost.
Figure~\ref{figure:full_mnist_figure} compares the RRE values of different \GIFS variants.
As in the main experiments, performance is non-monotonic in the candidate pool size $m$: increasing $m$ improves RRE up to a certain point, here around $m=60$, after which performance degrades.

Finally, we repeat the MNIST experiment on the full dataset of $60{,}000$ training samples.
Figure~\ref{figure:cnn_figure} compares the RRE values of different \GIFS variants.
Here, the best performance is obtained at substantially larger pool sizes, with performance beginning to degrade beyond approximately $m=500$.
Interestingly, the pool size at which this degradation begins has a similar ratio to the training-set size as in the MNIST-5K experiment:
$\frac{40}{5000}\approx \frac{500}{60000}\approx 0.008.$
This suggests that the relevant scale of the candidate pool may depend on its size relative to the training set, rather than on its absolute size alone.

\subsection{
Joint removal of multiple samples per iteration
}\label{subsection:joint_removal}

We extend the results presented in Section \ref{section:experiments}, to include variants of \texttt{GIFS} where more than one sample is removed in each iteration. Specifically, we evaluate cases where $m\in\{20,40\}$ and $c\in\{1,3\}$. 
The rest of the experimental design, including the evaluation criterion, setup, and target functions, remains the same.

\begin{figure}
  \begin{center}
    \includegraphics{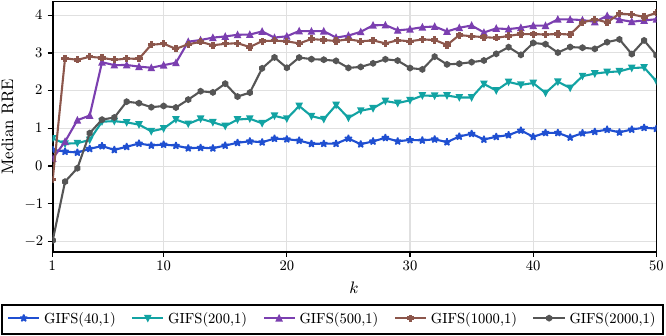}
  \end{center}
  \caption{{Accuracy of different \texttt{GIFS} variants vs. set size k, presented as the median RRE over 50 test samples for the full MNIST dataset trained on a 2-layer ReLU neural network.}}
\label{figure:full_mnist_figure}
\end{figure}

Figure \ref{figure:gifs_vs_greedy_joint_removals} compares different \texttt{GIFS} variants. Cases where $m$ is larger continue to outperform those with smaller $m$. However, performing removal of triplets does not yield a meaningful improvement in RRE overall. Although exact evaluation can capture non-additive structural effects (e.g. two samples that amplify the influence of each other), it is still subject to error induced by the influence function approximation. If an influential sample is masked by others, it may fail to enter the screening stage of \texttt{GIFS}. Thus, joint evaluation may help identify combinations of samples with weak group influence, but it is less effective at recovering truly influential samples that were excluded during screening. 

Next, we illustrate the discussion of Section \ref{subsection:runtime_analysis} regarding runtime improvement when influence function computation is costly. 
For $m=10$, \eqref{eq:alpha_condition} predicts that removing two samples per iteration is faster than removing one when $\alpha > 25$, assuming a common cost for each candidate refit. 
On MNIST-5K, as Table \ref{table:gifs_joint_removal_runtimes}, we estimate $\hat\alpha=8.36$ yet \texttt{GIFS(10,2)} is slightly faster than \texttt{GIFS(10,1)}.
To see why, observe that increasing $c$ from $1$ to $2$ increases the number of refits per iteration from $10$ to $45$, whereas the measured refitting time increases only from $0.61$ to $1.50$ minutes, a factor of $2.46$. This is explained by variation of the cost of candidate refit in practice.

Each refit is warm-started from the current estimate and runs until the training loss stabilizes. Preliminary runs suggest that refits after pair removal often reach this stopping criterion in fewer optimization steps. The larger initial gradients observed after pair removal affect Adam’s normalization of subsequent updates, so that the improvement in training loss falls below the stopping threshold earlier. 
In exploratory runs, the difference in refit lengths between \(c=1\) and \(c=2\) appeared to vanish both with vanilla gradient descent and with smaller values of Adam’s \(\beta_1\) and \(\beta_2\).

\begin{figure}
  \begin{center}
    \includegraphics{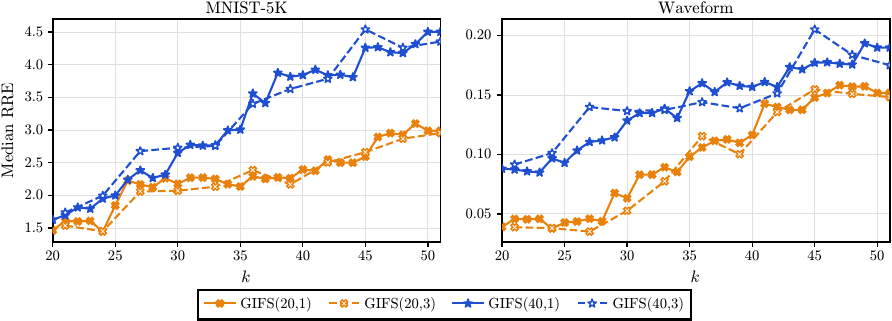}
  \caption{Median RRE as a function of $k$ for different \texttt{GIFS} variants, over 50 test samples.}
\label{figure:gifs_vs_greedy_joint_removals}
  \end{center}
\end{figure}

\begin{table}
  \caption{Runtime comparison of different \texttt{GIFS} variants over 50 test runs.}
  \centering
\resizebox{\columnwidth}{!}
{
	\begin{tabular}{cccccc}
        \toprule
        & & \multicolumn{3}{c}{Median Iteration CPU Time (minutes)} & \\
        \cmidrule(lr){3-5}
        Dataset & Algorithm  & IF Computations & Model Refittings & Total  & Median Method Runtime \\
        \midrule

        \multirow{3}{*}{\makecell[c]{MNIST \\ (n=5000; p=784) \\ Estimated $\alpha=8.36$}}
        & \texttt{GIFS(10,1)} & 0.51   & 0.61   & 1.12   & 56.00 \\
        & \texttt{GIFS(10,2)} & 0.51   & 1.50   & 2.01   & 50.25 \\ 
        \\
        \midrule
        \bottomrule
\end{tabular}
}
  \label{table:gifs_joint_removal_runtimes}
\end{table}

\subsection{Synthetic Datasets Experiments}\label{subsection:synthetic_experiments}
Here we present experimental results for $k$-MISS accuracy on synthetic datasets.
We consider OLS and logistic regression models, and two-layer ReLU neural networks (NNs). 
In all settings, $\bx$ is sampled from a standard Gaussian distribution, $\bx\sim\mathcal{N}(\mathbf{0},I_p).$ 
For OLS and logistic regression models we consider three response generative models:
\begin{itemize}[leftmargin=10pt]
    \item \textbf{Sub-Gaussian tail}: $y=\bx^\top\mathbf{1}_p+\epsilon$, where $\epsilon\sim\mathcal{N}(0,2)$.
    \item \textbf{Heavy tailed}: $y=\bx^\top\mathbf{1}_p+\epsilon$, where $\epsilon\sim\text{Pareto}_0(1.5)$ and $\text{Pareto}_0(\alpha)$ refers to a Pareto distribution with shape $\alpha$ shifted to have zero mean.
    \item \textbf{Misspecified}: $y=\bx^\top\mathbf{1}_p+\frac12(\bx_1^2-1)+\epsilon$, where $\epsilon\sim\mathcal{N}(0,1)$. 
\end{itemize}
In the case of logistic regression, the binary label is defined as $1$ if $\sigma(y)>0.5$ and $0$ otherwise, where $\sigma:\R\rightarrow(0,1)$ is the sigmoid function $\sigma(z)=(1+\exp(-z))^{-1}$.
For the NN models, we use a teacher-student model: we pass the input $\bx$ through a \emph{fixed} 2-layer ReLU NN, which we refer to as the "teacher", and record its output. The label y is then sampled as a Bernoulli random variable with probability given by the sigmoid of this output. This introduces noise into the data generating process. The trained neural network is the "student" network.

For OLS and logistic regression, we define the target function $\phi(\cdot)$ as the value of the first coefficient of the fitted predictor $\btheta_1$.
Namely, $\phi(\btheta) = \theta_1$. 
For NN models, we define the target function as the predicted logit of the correct class of a given test sample.

Finally, in each simulation, we sample $n=1000$ training points from a generative model. We vary the following parameters:
\begin{itemize}[leftmargin=10pt]
    \item \textbf{Input dimension $\mathbf{p}$}: $1,2,5,10$.
    \item \textbf{Deleted set size $\mathbf{k}$}: $10, 50, 100, 200$ (meaning 1\%, 5\%, 10\% and 20\% of the training set).
\end{itemize}
For the neural network models, the following parameters were varied as well:
\begin{itemize}[leftmargin=10pt]
    \item \textbf{Teacher hidden layer dimension}: $3,6$.
    \item \textbf{Teacher bias neuron}: the teacher network can either have a bias neuron in its input or not.
    \item \textbf{Student hidden layer dimension}: $2,4$, which creates both over-parameterized and under-parameterized settings.  
\end{itemize}
We repeat each unique combination of generative model and simulation parameters 10 times. 

\paragraph{RRE Results.}
Figure \ref{figure:gifs_vs_greedy_synthetic_datasets} compares the median RRE values achieved by different $k$-MISS algorithms for neural network models. All tested \texttt{GIFS} are more accurate than \texttt{1-GREEDY}. 
As in the main experiments, for  OLS and logistic regression, all evaluated \texttt{GIFS} select the same set as \texttt{1-GREEDY}.

\begin{figure}
  \begin{center}
    \includegraphics{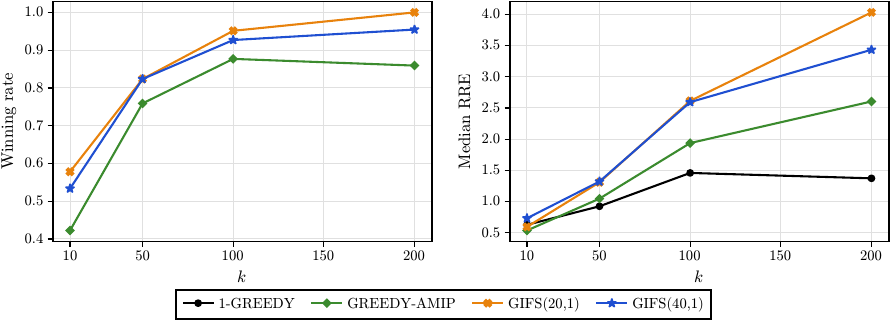}
  \end{center}
  \caption{Performance of different $k$-MISS algorithms. \textbf{Left}: Winning rate: the proportion of instances where an algorithm yielded higher RRE than \texttt{1-GREEDY}. \textbf{Right}: Median RRE over all synthetic datasets.}
\label{figure:gifs_vs_greedy_synthetic_datasets}
\end{figure}

\subsection{Empirical Justification for Warm-Start Models Refittings}
\label{appendix:warm_start_verification}

{
In the main experiments, all refittings are warm-started from the current estimate. 
That is, instead of full refitting, we perform ERM with the $j$-sample excluded, but from a warm start, initialized at $\hat\theta$.
This substantially reduces the computational cost of the greedy procedures, as each refitting requires 4-5 times less training iterations, but raises the question of whether the measured removal effects differ from those obtained by refitting "from scratch". 
To assess this, we repeated the GIFS experiments under both refitting protocols and compared the resulting RRE values.}

{Figure \ref{figure:algs_warm_start_vs_from_scratch} shows the distribution of the signed difference between 
$\text{RRE}_{\text{warm}}$ and $\text{RRE}_{\text{scratch}}$
for several $k$-MISS algorithm for the MNIST and Waveform datasets. Across all algorithms, the distributions are tightly concentrated around zero. Thus, warm-started refitting and from-scratch refitting yield nearly identical removal effects. This suggests that the empirical conclusions are not driven by the warm-starting protocol, while warm-starts provide a substantial computational advantage.}

\begin{figure}
  \begin{center}
    \includegraphics{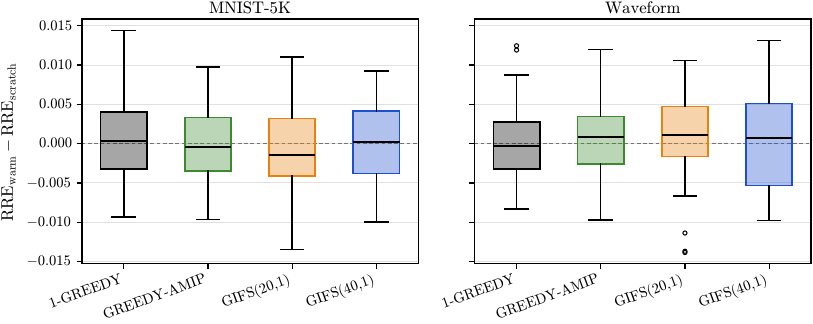}
  \end{center}
  \caption{
  Sensitivity of the measured removal effect to the refitting protocol. For each algorithm, the boxplot shows the distribution of the signed difference $\mathrm{RRE}_{\mathrm{warm}}-\mathrm{RRE}_{\mathrm{scratch}}$ across values of $k$ and $50$ test instances. The center line denotes the median, the lower and upper edges of the box denote the first and third quartiles, respectively, and the whiskers extend to the most extreme points within 1.5 times the interquartile range from the quartiles.
  }
\label{figure:algs_warm_start_vs_from_scratch}
\end{figure}

\subsection{Comparison of \GIFS and \GG
for individual realizations}
\label{subsection:realization_level_comparison}
Section~\ref{section:experiments} presents the winning rate of \GIFS variants over \GG. Here, we present realizations-level comparison between \texttt{GIFS(m=40,c=1)} and \GG for specific $k$ values across the MNIST-5K and Waveform datasets. Figure~\ref{fig:realizations_comparison_gifs_1g} compares the two algorithms for $k\in\{30,40,50\}$ for the $60$ realizations of the main experiment. Even for the cases where \GIFS achieves a lower RRE, hence outputs a less influential subset, it is not too different than the RRE of \GG. That is, the algorithms accuracy is indeed comparable. In order to test the significance of these results, we apply one-sided exact sign tests, one for each dataset. The null hypothesis is that either method is equally likely to achieve the larger RRE for $k=50$. That is, under the null hypothesis, cases where \GIFS finds a better solution than \GG are coincidental. The resulting $p$-values are $1.04\times10^{-11}$ for MNIST-5K and $10^{-4}$ for Waveform. This provides strong evidence to reject the null hypothesis and confirm the statistical significance of our gains. 
\begin{figure}[t]
    \centering

    \mysubfig{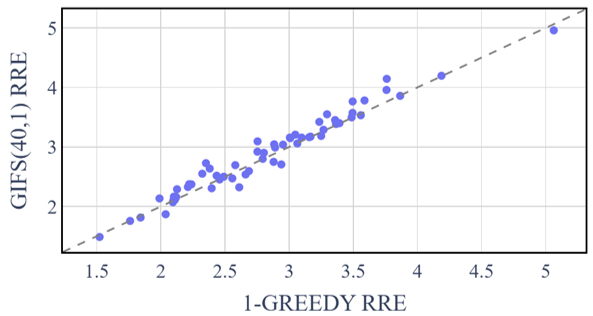}
             {MNIST-5K, $k=30$}
             {subfig:mnist_5k_k30}
    \hfill
    \mysubfig{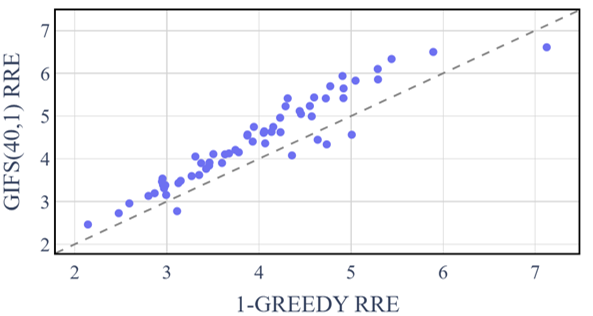}
             {MNIST-5K, $k=40$}
             {subfig:mnist_5k_k40}
    \hfill
    \mysubfig{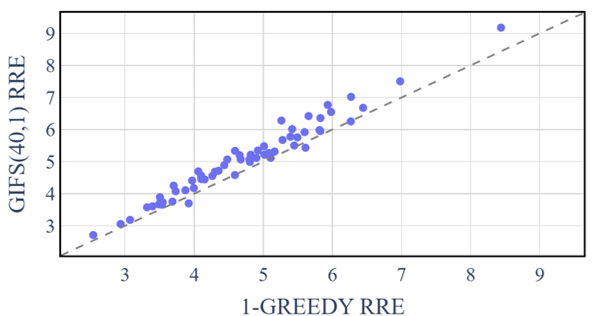}
             {MNIST-5K, $k=50$}
             {subfig:mnist_5k_k50}

    \medskip

    \mysubfig{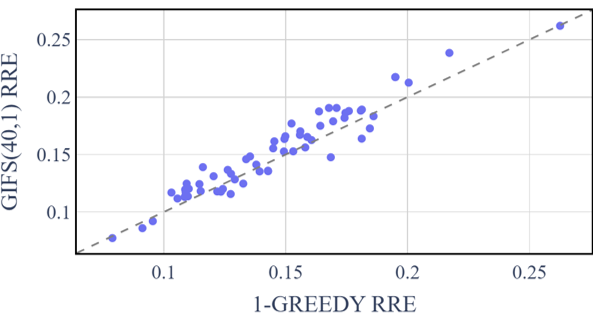}
             {Wavefrom, $k=30$}
             {subfig:waveform_k30}
    \hfill
    \mysubfig{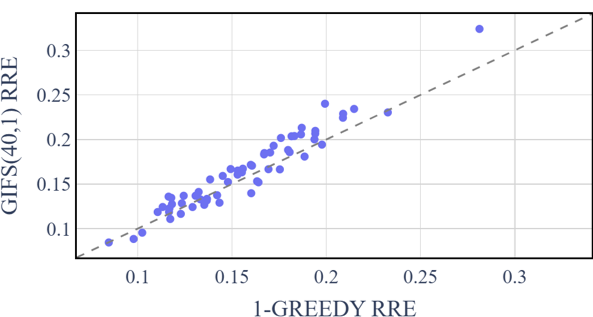}
             {Wavefrom, $k=40$}
             {subfig:waveform_k40}
    \hfill
    \mysubfig{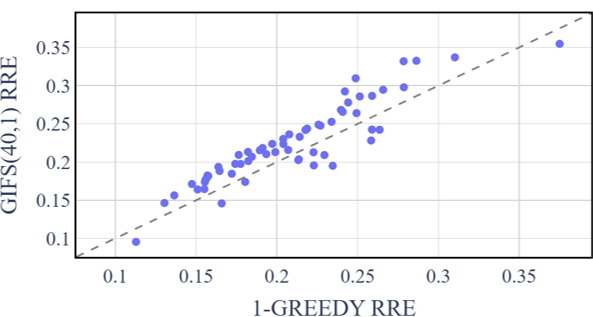}
             {Wavefrom, $k=50$}
             {subfig:waveform_k50}

    \caption{Comparisons of $60$ different realizations of \texttt{GIFS(m=40,c=1)} and \GG for the MNIST-5K and Waveform datasets, measured by each method's RRE for a specific $k$ value. The $y=x$ graph is plotted as a gray dashed line.}
    \label{fig:realizations_comparison_gifs_1g}
\end{figure}

\section{Experimental and implementation details}\label{appendix:experiments_details}
This section provides technical details needed to reproduce the empirical results presented in 
the paper.

\paragraph{Network architectures.}
For MNIST and Waveform, we use two-layer fully connected networks with a
ReLU hidden layer. Each MNIST image is flattened into a vector of 784
inputs, and the hidden layer contains 128 units. For Waveform, the hidden
layer contains 4 units. The output layer produces one logit per class,
and we apply softmax to obtain class probabilities.

For the Fashion-MNIST CNN experiment, we use two convolutional layers
with 16 and 32 output channels, respectively. Each layer uses
$3\times3$ filters and is followed by a ReLU activation and
$2\times2$ pooling. The resulting features are passed through a fully
connected ReLU layer with 128 units and a linear output layer with 10
units. The training regimes used for the separate comparison with
\texttt{SOURCE} are described in Appendix~\ref{subsection:comparison_to_unrolling}.

\paragraph{Training and refitting.}
In the main neural-network experiments, we minimize the cross-entropy
loss using Adam with a learning rate of $0.01$ and the default Adam
parameters in PyTorch~2.6.0. We train for at most 300 epochs, and stop if the improvement
in training loss is smaller than $0.001$ for three consecutive epochs.
At each removal step, we initialize each candidate refit at the current
parameter estimate and train on the samples retained after the candidate
removal.

\paragraph{Influence-function computations.}
At removal step $t$, let $H^{(t)}$ denote the Hessian of the mean
cross-entropy loss on the remaining training samples, evaluated at the
current estimate $\hat\theta^{(t)}$. For the target-class logit $\phi$,
we use conjugate gradients to solve
\[
  (H^{(t)}+10^{-2}I)v
  = \nabla_\theta\phi(\hat\theta^{(t)}),
\]
following the implementation of \citet{miss_challenges_2024}. We compute
Hessian-vector products by automatic differentiation. The solver starts
at $v=0$ and stops when the Euclidean norm of the residual falls below
$10^{-6}$ or after 150 iterations. It also stops if the absolute value
of the step denominator falls below $10^{-12}$. We use the resulting
vector to compute the IF score of each remaining training sample.

\paragraph{Averaging across fits.}
For each test target, we repeat fitting and refitting using five random
seeds. At the screening stage, we average each training sample's IF
score across the five fits and retain the $m$ samples with the highest
average scores. At the refitting stage, we evaluate each candidate
removal by averaging the target-class logit across its five refits.
This gives one selected removal set per test target and removal
budget $k$.

\paragraph{Computational resources.}
We run the experiments on an internal HPC cluster running AlmaLinux~8.10.
Each job uses a CPU-only node equipped with dual AMD EPYC~9354 processors
(64 cores and 128 threads in total, 3.25\,GHz) and 500\,GB of memory.
{
\section{Reducing the Computational Cost of \texttt{GIFS}}
\label{appendix:reducing_cost}

The formulation of \texttt{GIFS} in Section~\ref{subsection:runtime_analysis} uses exact
IF-scores for screening and exact ERM refits for candidate evaluation.
For large $n$ or $p$, either stage may become expensive. Since \texttt{GIFS}
naturally separates screening from evaluation, the two stages can be
accelerated independently using scalable approximations. We discuss several
such possibilities below. These are computational extensions and future
directions rather than contributions evaluated in this work.

\subsection{Accelerating Influence Score Computations}
\label{appendix:accelerating_if}

As established in Section~\ref{subsection:runtime_analysis}, computing the
exact IF-scores of all training samples at one iteration of \texttt{GIFS} costs
$F(n)\approx C_{\text{\tiny IF}}\big(p^3+np^2\big)$.
In the high-dimensional regime where $F(n) \gg m\,R(n)$, this term dominates the runtime of
\texttt{GIFS} through $\alpha=F(n)/R(n)$ in \eqref{eq:gifs_speedup_factor}, and
is therefore the one worth reducing.

Both of its parts, $np^2$ and $p^3$, arise from the same operation: forming the Hessian and
solving a linear system with it.
This is known in the literature as  the inverse Hessian-vector
product (iHVP) problem. 
The idea is to avoid forming the Hessian and computing its inverse explicitly.
Instead, iterative solvers and parametric approximations can be used to approximate the iHVP.

Since all $n$ IF-scores share the same left factor $\nabla_{\btheta}\phi^\top H^{-1}$, 
it is sufficient to compute the iHVP once and then take inner products with the per-sample gradients.
The literature on iHVP solvers is by now extensive; we mention here only two methods and refer 
the reader to the relevant literature \citep{wang2025better,hammoudeh2024training}.

The first method we mention is LiSSA \citep{agarwal2017second}, 
which approximates the inverse Hessian by a truncated Neumann expansion evaluated stochastically. 
Specifically, 
the vector $H^{-1}\bv$ is approximated by a truncated Neumann series with $T$ terms,
\[
H^{-1}\bv \;\approx\; \sum_{j=0}^{T-1} \gamma\,(I-\gamma H)^j\,\bv,
\]
which converges provided $\gamma\|H\|\leq 1$.
Written recursively, the partial sums obey $\bv_0=\mathbf{0}$ and
$\bv_j = \gamma\bv + (I-\gamma H)\,\bv_{j-1}$ for $j=1,\dots,T$.
Hence, $\bv_T$ is the resulting estimate of $H^{-1}\bv$.
Instead of using the exact Hessian, 
LiSSA replaces this product by a stochastic estimate:
at step $j$ it draws a mini-batch of size $B$ and forms
$\frac{1}{B}\sum_{i=1}^B \nabla^2_{\btheta}\ell(\bz_i;\btheta)\,\bv_{j-1}$,
an unbiased estimate of $H\bv_{j-1}$.
This can be computed efficiently by automatic differentiation, 
without forming the Hessian explicitly, 
at cost $O(Bp)$ per step.
The whole procedure is repeated $r$ times and averaged to reduce variance. 
Thus, the total cost of scoring all $n$ samples costs $O(np+rTBp)$.
LiSSA is simple, its output is unbiased estimates for $H\bv$, and consistent as $T$ grows.
Empirically, however, it converges slowly and is sensitive to the choice of $\gamma$, 
needing many iterations to reach a given accuracy, especially for deep networks
\citet{koh2017understanding}.

A recent and promising alternative is ASTRA \citep{wang2025better}, which keeps
the stochastic Neumann iteration but preconditions it using an Eigenvalue-corrected Kronecker Factorization (EKFAC) \citep{martens2015optimizing,george2018fast}
approximation of the curvature. 
Preconditioning targets exactly the quantity that limits LiSSA, the effective conditioning of the problem, and the reported
effect is substantial: comparable accuracy in a few hundred iterations rather
than thousands. 
Building the preconditioner is not free, but it is much cheaper than a direct inversion. 
For example, for a multilayer perceptron with $p$ parameters, $L=O(1)$ layers and equal input and output dimensions in
every layer, EKFAC costs $O(p^{3/2})$. 
The overall cost of ASTRA is the sum of the cost of building the preconditioner and the cost of the stochastic Neumann iteration, 
for a total of $O(p^{3/2}+np+rTBp)$.
While the computational cost of ASTRA seems similar to LiSSA,
as reported by \citet{wang2025better}, 
the number of iterations $r$ and $T$ needed to reach a given accuracy is smaller,
resulting in a more efficient overall procedure.

These approximations are particularly natural for \texttt{GIFS}. 
Screening does not require numerically accurate IF values. 
It only requires the relevant candidates to remain near the top of the ranking, and in particular inside the top-$m$ pool. 
Thus, substantially coarser iHVP approximations may suffice for screening than for methods that use the IF values directly for final selection.

\subsection{Accelerating Model Refittings}
\label{appendix:accelerating_refitting}

The second stage evaluates $\binom{m}{c}$ candidate subsets, at a cost of
$\binom{m}{c}R(n)$ per iteration. This term dominates when
$\binom{m}{c}\gtrsim\alpha$, including many low-dimensional settings where
influence-score computation is relatively cheap.

A first acceleration is warm-starting. Each candidate refit is initialized at
the current estimate $\wbt_{-S^{(t)}}$ rather than trained from
scratch. In our experiments this reduces a refit to roughly $10$--$30$
gradient steps while producing solutions comparable to full retraining
(Section~\ref{subsection:runtime_analysis} and
Appendix~\ref{appendix:warm_start_verification}).

A more aggressive alternative is to replace exact refitting by a candidate-specific surrogate. 
This approximation must be more accurate than the screening scores themselves. 
The screening stage only determines which candidates enter the pool, whereas the evaluation stage determines the final selection. 
Using the same IF approximation for both stages would effectively collapse \texttt{GIFS} back toward \AMIP or \GAMIP.
{Below we describe two approximations that plausibly meet this requirement, and leave their analysis to future work.}

\paragraph{Second-order influence functions.}
\citet{basu2020second} derive a closed-form second-order estimate of the effect of removing a group
of samples. This estimate can in turn be optimised over relaxed, continuous selection variables by
projected gradient descent, turning the discrete search over subsets into a continuous one. Within
\texttt{GIFS} the optimisation ranges over $m$ rather than $n$ selection variables, which is
precisely the reduction that screening delivers.

\paragraph{Single Newton steps.}
Another effective alternative is to compute a single Newton step starting from $\wbt_{-S^{(t)}}$ for each candidate.
Recent theoretical and empirical findings \citep{rubinstein2026accuracy} establish that single Newton steps provide highly accurate approximations to exact leave-subset-out effects by capturing candidate-specific curvature changes. 
Within \texttt{GIFS}, the primary computational bottleneck of Newton updates (evaluating separate inverse Hessians) is naturally mitigated because it is applied exclusively to the $m \ll n$ screened candidates.
}

\end{document}